%% file: main.tex
\documentclass[10pt,twocolumn,letterpaper]{article}

\usepackage[pagenumbers]{cvpr} % To force page numbers, e.g. for an arXiv version
\usepackage{xcolor}
\usepackage{colortbl}
\usepackage{tabularx}
\usepackage{pifont}

\definecolor{kiwiheader}{RGB}{230,238,248}
\definecolor{kiwihighlight}{RGB}{232,245,233}
\definecolor{kiwiaccent}{RGB}{35,110,65}
\definecolor{col1}{HTML}{F4C4BC} 
\definecolor{col2}{HTML}{BFD8F3} 
\input{preamble}
\definecolor{cvprblue}{rgb}{0.21,0.49,0.74}
\usepackage[pagebackref,breaklinks,colorlinks,allcolors=cvprblue]{hyperref}

\def\confName{CVPR}
\def\confYear{2027}

\title{KIWI: An Adaptive Robot Policy with Key-Interval World Imagination 
}

\author{%
Zeyang Bai\textsuperscript{1,2,*}\quad
Kaichen Zhou\textsuperscript{2,3,*}\quad
Xinhai Chang\textsuperscript{2}\quad
Feng Chen\textsuperscript{4}\\
Nan Huang\textsuperscript{5}\quad
Mengyu Wang\textsuperscript{3,\textdagger}\quad
Fangneng Zhan\textsuperscript{1,\textdagger}\\[4pt]
{\small \textsuperscript{1}The Hong Kong University of Science and Technology\quad
\textsuperscript{2}Massachusetts Institute of Technology}\\
{\small \textsuperscript{3}Harvard University\quad
\textsuperscript{4}The University of Hong Kong\quad
\textsuperscript{5}University of Illinois Urbana-Champaign}%
}

\begin{document}
\twocolumn[{%
\renewcommand\twocolumn[1][]{#1}%
\maketitle
\vspace{-3em}
\begin{center}
  \centering
  \includegraphics[width=\textwidth]{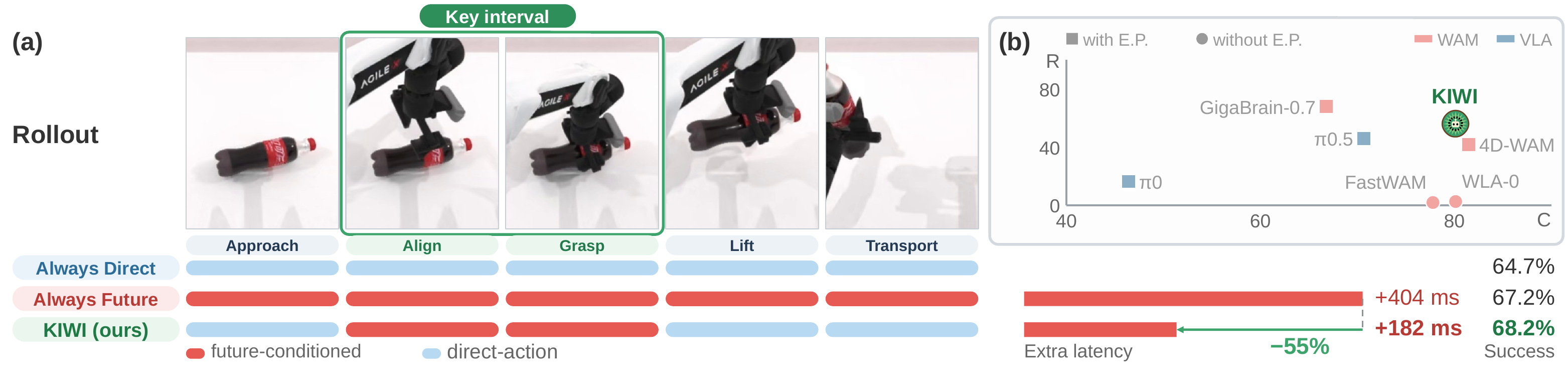}
\vspace{-2.5em}
  \captionof{figure}{\textbf{Adaptive world-model invocation with \method.}
  (a) A RoboTwin 2.0 rollout split into five action chunks, with the key interval of the grasp outlined, and the per-chunk execution paths of three configurations of the same checkpoint.
  The always-future-conditioned configuration runs the World Expert on every chunk, the direct-action configuration omits it, and \method\ invokes it only within the key interval.
  Each row also reports the additional latency per chunk of future-world computation on an H20 GPU (red) and the average RoboTwin 2.0 success rate.
  \method\ reduces the additional latency by 55\% relative to the always-future-conditioned configuration while matching its success rate.
  (b) Clean (C) and clean-to-randomized (R) success rates (\%) on RoboTwin 2.0 against existing VLA and WAM policies.
  E.P. denotes additional embodied robot-action pretraining.}
  \label{fig:teaser}
\end{center}
\vspace{-0.6em}
}]
\begingroup
\renewcommand{\thefootnote}{\fnsymbol{footnote}}
\footnotetext[1]{Equal contribution.}
\footnotetext[2]{Corresponding authors.}
\endgroup
\input{sec/0_abstract}    
\vspace{-1.5em}
\input{sec/1_intro}
\input{sec/2_related}
\input{sec/3_method}
\input{sec/4_experiments}
\input{sec/5_limitations}
% Flush all main-text figures and tables before the disclosure and references.
% \clearpage
\input{sec/6_llm_usage}
{
    \small
    \bibliographystyle{ieeenat_fullname}
    \bibliography{main}
}

\input{sec/X_suppl}

\end{document}

%% file: preamble.tex
\newcommand{\method}{KIWI}

\newcommand{\cmark}{\ding{51}}
\newcommand{\xmark}{\ding{55}}

%% file: sec/0_abstract.tex
\begin{abstract}
Reliable robot manipulation requires policies to convert visual observations and language instructions into closed-loop actions in dynamic scenes and during object interactions.
World Action Models (WAMs) address this challenge by coupling action generation with representations of future world observations.
However, such predictive computation can be expensive to repeat throughout a rollout, and its utility may vary across execution stages.
Specifically, free-space motion can often be handled by action generation alone, while key intervals involving contact or fine-grained interaction may benefit from explicitly computed future information.
We investigate whether this uneven demand for predictive computation can be exploited to achieve a more favorable trade-off between task success and inference cost.
We introduce \textbf{KIWI} (\textbf{K}ey-\textbf{I}nterval \textbf{W}orld \textbf{I}magination), a robot policy that decides whether to use world imagination for each action chunk prediction. When enabled, the policy predicts future world representations and uses their keys and values to guide action generation. Otherwise, it skips future prediction and follows a direct-action path to reduce inference cost.
% a robot policy that decides for each action chunk whether to take a world state as a condition.
% With world state as a condition, the policy firstly predict future world representations and using their keys and values to guide action generation.
% Otherwise, it follows an action-only path and runs in Vision-Language-Action (VLA) mode for efficient rollouts.
On RoboTwin 2.0, KIWI reaches 68.20\% average success without additional embodied robot-action pretraining, matching always-on world conditioning of the same checkpoint (67.23\%) while reducing the additional latency by \textbf{55.0\%}.
KIWI also remains effective for dexterous manipulation on DexJoCo and real-world DexHoldem.
More details can be found at our \href{https://baizey.rvosuke.com/kiwi/}{project page}.
\end{abstract}

%% file: sec/1_intro.tex
\section{Introduction}
\label{sec:intro}
Embodied robot manipulation requires policies capable of adapting to complex and contact-rich environments where the robot's own actions continuously alter object poses and scene dynamics.
While Vision-Language-Action (VLA) models directly map visual observations and language instructions to actions~\cite{brohan2023rt2,kim2024openvla,black2025pi0}, recent World Action Models (WAMs) extend this paradigm by also predicting how the observed scene will evolve~\cite{yuan2026fastwam,zhang2026imagewam}.
Trained with explicit supervision on future prediction, WAMs learn representations of state transitions that a single observation does not reveal.
Such representations can inform action generation, especially when the next move depends on the physical outcome of an imminent interaction.

To use these predictive representations at inference, existing architectures typically generate future observations or extract world features before predicting every action chunk~\cite{yuan2026fastwam,zhang2026imagewam}.
However, these approaches apply the same execution strategy to every action chunk in a rollout.
Consequently, current comparisons only measure the average utility of world-model computation, leaving open whether it is uniform across a task or concentrated in specific stages.

In this work, we hypothesize that the value of world-model computation is concentrated in \textit{key intervals}, segments involving contact or fine-grained interaction where the outcome of the interaction may dictate the subsequent action.
During free-space motion, the current observation and task progress are typically sufficient to determine the next action.
% In contrast, interactions such as grasping, insertion, and placement require anticipating how contact will change the object's pose relative to the robot and its environment.
In contrast, interactions such as grasping and insertion require anticipating how contact changes the object's pose relative to the robot and its environment.

We introduce \textbf{KIWI} (\textbf{K}ey-\textbf{I}nterval \textbf{W}orld \textbf{I}magination), an adaptive World Action Model that routes each action chunk to either a direct-action path or a future-conditioned path, as illustrated in Fig.~\ref{fig:teaser}.
Specifically, a lightweight key-interval predictor (KIP) scores the upcoming action chunk using the shared tokens produced by the vision-language model (VLM) encoder.
If KIP marks the chunk as a key interval, a World Expert denoises a future-world latent, and each Action Expert layer attends to the keys and values of the corresponding World Expert layer during action generation.
Otherwise, the World Expert is bypassed entirely.
To anticipate the dynamics of these key intervals, the World Expert should capture scene geometry and object motion.
Because future RGB prediction models these properties only implicitly, we additionally train the World Expert to predict future depth and current-to-future optical flow alongside future RGB.
This supervision encourages the World Expert to encode geometric and motion cues in the features used by the Action Expert.

On the dual-arm RoboTwin 2.0 benchmark~\cite{chen2025robotwin}, KIWI reaches 68.20\% average success without additional embodied robot-action pretraining, comparable to GigaBrain-0.7~\cite{gigabrain2026} (67.36\%), which relies on embodied pretraining and a world value model, and matching always-on world conditioning of the same checkpoint (67.23\%).
KIWI invokes the World Expert on only \textbf{47.34\%} of action chunks, reducing the additional latency over direct-action execution by \textbf{55.0\%}.
Under a comparable invocation budget, random and periodic routing reach only 65.76\% and 66.14\%, respectively, which indicates that the timing of world-model computation affects success.
KIWI also achieves 42.8\% average success on the dexterous-hand DexJoCo benchmark~\cite{wang2026dexjoco} and raises scene-preserving success by 40 percentage points over WLA-0~\cite{yang2026wla} on four real-world dexterous manipulation tasks from DexHoldem~\cite{chen2026dexholdem}.

% ~\TODO{Determine the Contributions}
We summarize our primary contributions as follows:
\begin{itemize}
  \item We formulate world-model use in robot policies as a per-chunk routing problem, hypothesizing that its value is concentrated in key intervals involving contact or fine-grained interaction.
  \item We introduce KIWI, which predicts these key intervals and routes each chunk to either the direct-action path or the future-conditioned path. Its World Expert is additionally supervised with future depth and optical flow to encode scene geometry and motion.
  \item We show on RoboTwin 2.0 that KIWI matches the success rate of always-on world conditioning at lower latency and outperforms random and periodic routing under a comparable invocation budget, with additional dexterous manipulation evaluations on DexJoCo and real-world DexHoldem.
\end{itemize}

%% file: sec/2_related.tex
\begin{figure*}[t]
  \vspace{-2em}
  \centering
  \includegraphics[width=\textwidth]{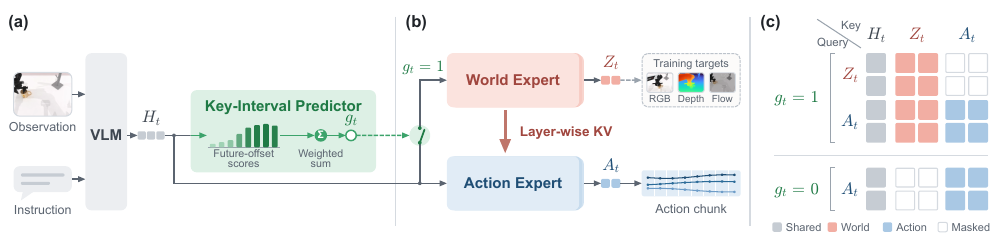}
  \vspace{-2em}
  \caption{\textbf{Inference overview of \method.}
  (a) The VLM encodes the observation and instruction as shared tokens $H_t$.
  KIP thresholds a weighted sum of future-offset scores at $\theta$ to produce $g_t$ (Eq.~(\ref{eq:gate})).
  (b) The AE generates $A_t$ for each chunk. When $g_t=1$, the WE denoises $Z_t$ and supplies layer-wise keys and values to the AE.
  The gray dashed box shows training-only targets (future RGB, depth, and flow), which are not decoded at inference.
  (c) Inference attention masks for both gate values. Rows are queries and columns are keys. The WE never attends to $A_t$, so world conditioning is one-way.}
  \label{fig:kiwi_architecture}
  \vspace{-2em}
\end{figure*}

\section{Related Work}
\label{sec:related}

\begin{table}[t]
\centering
\caption{\textbf{Comparison with the closest prior work.}
Train and Test mark whether a world model is supervised during training and computed at test time.
Adaptive marks whether test-time computation is selected from the current input.
\method\ is the only method that decides whether to run the world model for each action chunk.
Its gate is trained on automatically annotated key-interval labels.}
\label{tab:related}
\vspace{-0.3cm}
\small
\setlength{\tabcolsep}{3.5pt}
\resizebox{\linewidth}{!}{%
\begin{tabular}{lcccl}
\toprule
 & \multicolumn{2}{c}{World model} & & World computation \\
\cmidrule(lr){2-3}
Method & Train & Test & Adaptive & at test time \\
\midrule
$\pi_{0.5}$~\cite{intelligence2025pi05} & \xmark & \xmark & \xmark & -- \\
DeeR-VLA~\cite{yue2024deervla} & \xmark & \xmark & \cmark & -- \\
Fast-WAM~\cite{yuan2026fastwam} & \cmark & \xmark & \xmark & Off by default \\
WLA-0~\cite{yang2026wla} & \cmark & \xmark & \xmark & Off by default \\
ImageWAM~\cite{zhang2026imagewam} & \cmark & \cmark & \xmark & Every chunk \\
DiT4DiT~\cite{ma2026dit4dit} & \cmark & \cmark & \xmark & Every chunk \\
GlanceWAM~\cite{wang2026glancewam} & \cmark & \cmark & \xmark & Fixed slow clock \\
\midrule
\rowcolor{green!7}
\textbf{\method\ (ours)} & \cmark & \cmark & \cmark & \textbf{Learned, per chunk} \\
\bottomrule
\end{tabular}%
}
\vspace{-0.8cm}
\end{table}

\subsection{Vision-Language-Action Policies}

Language provides a natural interface for specifying robot goals, decomposing long-horizon tasks, and steering behavior across diverse manipulation settings.
Recent Vision-Language-Action (VLA) policies build on pretrained vision-language representations and train action heads for robot control, enabling instruction-conditioned manipulation beyond task-specific visuomotor policies~\cite{brohan2022rt1,driess2023palme,brohan2023rt2,openx2023rtx,octo2024,kim2024openvla,black2025pi0,intelligence2025pi05,kim2025openvlaoft,bu2025univla,hou2025dita,yue2024deervla,li2025cogvla,nvidia2025grootn1,liu2026rdt2}.
Action chunking further improves temporal consistency by predicting multiple low-level controls per decision step~\cite{zhao2023act}, and diffusion or flow-based action heads provide flexible generative formulations for continuous action distributions~\cite{chi2023diffusionpolicy,liu2024rdt,lipman2023flow,black2025pi0,hou2025dita}.
These designs provide the basis for our direct-action path, where the policy predicts the next action chunk from vision-language context and proprioception without invoking an explicit world model.
Despite this progress, standard VLA execution primarily relies on the current observation and learned action priors at each decision point.
This reliance is often sufficient for free-space motion, but it can leave the next action under-specified in key intervals involving contact, where a small change in object pose, alignment, or support relation determines that action.
\method\ keeps this VLA-style direct-action path as the default computation and invokes future-conditioned computation only when the action chunk calls for it.

\subsection{World Modeling for Policy Learning}

World modeling has been increasingly incorporated into policy learning to expose future scene dynamics that are not explicit in a single observation~\cite{ha2018worldmodels}.
Recent robot policies use future visual prediction, video-action diffusion, motion-aware visual reasoning, or future latent alignment as intermediate representations for action generation~\cite{hu2025vpp,bharadhwaj2024track2act,zhao2025cotvla,zhang2025dreamvla,feng2025vidar,collins2026flomo,zhu2025uwm,zheng2025flare,zhong2025flowvla,cen2025worldvla,yan2026svam,wang2026worlddit,ma2026dit4dit,bi2025motus}, while World Action Models (WAMs) more directly couple future prediction with robot control~\cite{yang2026wla,yuan2026fastwam,zhang2026imagewam,ye2026dreamzero,fan2026mobilewam,zheng2026dualwam,jiang2026arwam,owolabi2026smolwam,xu2026uniwam,zhang2026prowam,yang20264dwam}.
Some of these policies further combine future prediction with a world value model and large-scale embodied pretraining~\cite{gigabrain2026}.
Some methods generate future observations before action prediction, whereas others read intermediate generative features, such as attention keys and values, to condition the action model without decoding the full future frame~\cite{zhang2026imagewam,ma2026dit4dit}.
A related line of work uses video-model or world-action priors to steer policies and to rank candidate actions by imagined outcomes~\cite{kim2026cosmospolicy,wang2025lps,lin2026worldpilot,cui2026dreamsteer}.
Together, these works show that predictive world representations can improve robot policies, either by enriching action features or by supporting search over imagined outcomes.
Most existing WAM-style policies treat world modeling as a policy-level design choice: the policy either uses predictive representations throughout inference, or decouples future prediction from test-time action generation~\cite{yuan2026fastwam,zhou2026t}.
In contrast, \method\ decides for each chunk during a rollout whether to compute these representations.

\subsection{Efficient and Adaptive Inference}

Large VLA and WAM backbones make per-chunk inference expensive, and several works reduce this cost.
% For VLA policies, DeeR-VLA~\cite{yue2024deervla} adapts the depth of the multimodal language model to each situation through early exit.
% It adapts the vision-language computation and involves no world model.
DeeR-VLA adapts the depth of the multimodal language model to each situation through early exit, modulating only vision-language computation and involving no world model.
SteerAct~\cite{zhou2026steeract} adapts the timing and strength of activation steering using temporal feature patterns and a small set of outcome-labeled rollouts, while keeping the action model frozen.
For WAMs, the cost of future prediction is typically handled by a schedule fixed at design time.
Fast-WAM~\cite{yuan2026fastwam} retains world supervision during training and skips future prediction at test time.
Methods that read intermediate generative features run the world pass before every action chunk~\cite{zhang2026imagewam,ma2026dit4dit}.
GlanceWAM~\cite{wang2026glancewam} keeps test-time imagination and moves it off the control path.
An asynchronous proposer imagines a single lookahead frame on a slow clock, and the action head consumes the resulting latent at control rate.
In these WAMs, when the world model runs does not depend on the current state of the rollout.
\method\ makes this a learned per-chunk decision.
It predicts from the current observation and instruction whether the upcoming chunk is a key interval, and the World Expert runs only for such chunks.
Table~\ref{tab:related} summarizes this comparison.

%% file: sec/3_method.tex
\section{Method}
\label{sec:method}
\subsection{Overview}
\label{sec:overview}
\method\ routes each action chunk to either a direct-action path or a future-conditioned path, as shown in Fig.~\ref{fig:kiwi_architecture}.
At decision step $t$, the policy observes current and historical RGB images $o_{\le t}$, a language instruction $\ell$, and the proprioceptive state $s_t$, and predicts a chunk of $C$ actions $A_t=(a_t,\ldots,a_{t+C-1})$~\cite{zhao2023act}.
A VLM encoder~\cite{dang2026rynnbrain} processes $o_{\le t}$ and $\ell$ together with a fixed set of learnable query tokens~\cite{pan2025metaqueries}.
The hidden states of these query tokens form the shared tokens $H_t$, computed once per chunk and read by all subsequent modules.

The Action Expert (AE) generates the chunk with flow matching~\cite{lipman2023flow,black2025pi0}.
Starting from Gaussian noise, it integrates a learned velocity field:
\begin{equation}
  \frac{\mathrm{d}A^{\tau}}{\mathrm{d}\tau}
  = v_\theta\big(A^{\tau},\tau;\,H_t,s_t,\mathcal{W}_t\big),
  \qquad \tau\in[0,1],
  \label{eq:action_flow}
\end{equation}
in $K$ Euler steps, where $\mathcal{W}_t$ is an optional world context.
In the direct-action path, $\mathcal{W}_t=\varnothing$ and the AE uses the shared tokens and robot state without explicit future-scene keys and values.
In the future-conditioned path, a World Expert (WE) denoises a latent of the future scene, and $\mathcal{W}_t$ contains its attention keys and values (Sec.~\ref{sec:world_cond}). Both paths are inference paths of the same WAM.
Both paths share the VLM encoder and the same AE weights.

A Key-Interval Predictor (KIP) reads the shared tokens and outputs a binary gate $g_t$ for the whole chunk (Sec.~\ref{sec:kip}).
The policy takes the future-conditioned path when $g_t=1$ and the direct-action path otherwise.
Each chunk requires one encoder pass and $K$ AE evaluations, with an additional $G$ WE evaluations when $g_t=1$.
The expected cost therefore grows with the fraction of chunks routed to the WE.

% Hidden: replaced by the teaser (Fig.~\ref{fig:teaser}).
% \begin{figure*}[t]
%   \centering
%   \includegraphics[width=\textwidth]{fig/fig3.pdf}
%   \caption{Illustration of KIP-based routing during inference. KIP computes a routing score $S_t$ for each action chunk and activates the World Expert when $S_t>\theta$. Chunks near the key interaction follow the future-conditioned path, whereas the remaining chunks bypass the World Expert and use direct-action execution.}
%   \label{fig:kip_routing}
% \end{figure*}

\subsection{Future-Conditioned Action Generation}
\label{sec:world_cond}

To learn representations of future scene evolution, the WE is built on the Sana diffusion transformer~\cite{peebles2023dit,xie2024sana}.
Conditioned on the visual embeddings of the current observation and the shared tokens $H_t$, the WE denoises a latent $Z_t$ representing the scene at the end of the chunk~\cite{rombach2022ldm}.
During training, gradients from the world prediction loss propagate through $H_t$ to the VLM encoder, allowing future scene targets to supervise the shared representations.
The WE predicts both the appearance and the geometry of the scene at the end of the chunk.
For a chunk starting at frame $t$, the target consists of the main-view RGB image $I_{t+C}$, its depth map $D_{t+C}$, and the optical flow $F_{t\rightarrow t+C}$ from the current frame to that future frame.
Depth describes the 3D structure of the future scene and flow describes how the scene moves during the chunk.
To construct this world target, we encode the RGB target and an auxiliary depth--flow image separately with the same VAE $\mathcal{E}$~\cite{chen2024dcae}, then concatenate the two latent blocks:
\begin{equation}
  \begin{aligned}
    Q_{t+C}
    &=\operatorname{Codec}\big(D_{t+C},F_{t\rightarrow t+C}\big),\\
    Z_t
    &=\operatorname{Concat}_{c}\!\left(
      \mathcal{E}(I_{t+C}),\mathcal{E}(Q_{t+C})\right).
  \end{aligned}
\end{equation}
We estimate depth with Depth Anything 3~\cite{lin2025da3} and flow with a frozen SEA-RAFT~\cite{wang2024searaft}.
Both estimators are used only to build training targets and do not run at inference.
More details are specified in Appendix~\ref{sec:world-target}.
The WE is trained on the combined target latent $Z_t$ with the flow-matching objective:
\begin{equation}
  \begin{aligned}
    Z_t^{\sigma} &= (1-\sigma)Z_t+\sigma\epsilon_W,\\
    \mathcal{L}_W &= \big\|u_{\phi}(Z_t^{\sigma},\sigma;H_t,c_t)-(\epsilon_W-Z_t)\big\|_2^2,
  \end{aligned}
  \label{eq:world_loss}
\end{equation}
where $\epsilon_W\sim\mathcal{N}(0,I)$, $\sigma$ is the world noise level, and $c_t$ denotes the visual embeddings of the current observation.
The WE predicts the velocity $u_{\phi}$ with respect to $\sigma$.
In practice, the squared error is averaged over the valid elements of the RGB and depth--flow components separately, and the two terms are summed.
Since the combined latent is denoised by a single transformer, the depth--flow supervision directly acts on the features whose keys and values the AE reads.

The AE generates the action chunk conditioned on the current robot state $s_t$ and the same shared tokens $H_t$.
Since $H_t$ already encodes implicit world-aware priors, the AE can produce plausible actions for relatively smooth trajectories in the direct-action path.
However, to better capture complex scene dynamics, the AE further incorporates intermediate world keys and values into its attention in the future-conditioned path.
Specifically, at layer $l$, the WE exports the keys and values $(K_l^W,V_l^W)$ of its self-attention, and the paired AE attention block appends them to its own:
\begin{equation}
  \operatorname{Attn}\big(Q_l^A,\,[K_l^A;K_l^W],\,[V_l^A;V_l^W]\big),
  \label{eq:kv}
\end{equation}
where $[\cdot;\cdot]$ denotes concatenation along the token dimension, and layer $l$ of the WE pairs directly with layer $l$ of the AE since both experts share the same depth.
In the future-conditioned path, the two experts denoise jointly, and the $K$ AE steps are divided into $G$ consecutive stages, each paired with one WE evaluation.
As action representations change during denoising, each stage reads the keys and values of its paired WE evaluation, so the world context evolves together with the action latent.
In the direct-action path, the world keys and values are omitted, and Eq.~(\ref{eq:kv}) reduces to the original attention of the AE (Fig.~\ref{fig:kiwi_architecture}(c)).

\subsection{Key-Interval Predictor}
\label{sec:kip}

Before either expert runs, KIP decides whether the chunk takes the future-conditioned path.
We define key intervals as demonstration segments involving contact or fine-grained interaction, such as fine alignment, grasp establishment, and constrained manipulation.
We use a multimodal LLM to mark these intervals in each demonstration video given its task instruction, which yields a binary label for every frame.
The fraction of labeled frames is controlled by a budget-constrained generator--verifier protocol described in Appendix~\ref{sec:annotation}.

At step $t$, a lightweight Transformer~\cite{vaswani2017attention} head (Appendix~\ref{sec:appendix-kip}) takes the shared tokens $H_t$ and predicts a probability $p_h$ for each offset $h=0,\ldots,C-1$ within the chunk, estimating whether future frame $t+h$ lies in a key interval.
The head is trained via binary cross-entropy averaged over the valid labeled offsets $\mathcal{M}\subseteq\{0,\ldots,C-1\}$:
\begin{equation}
  \mathcal{L}_{\mathrm{KI}}=\frac{1}{|\mathcal{M}|}\sum_{h\in\mathcal{M}}\operatorname{BCE}(p_h,y_h),
  \label{eq:ki_loss}
\end{equation}
where $y_h\in\{0,1\}$ is the annotation label aligned with action $a_{t+h}$, and $\mathcal{M}$ excludes offsets introduced by episode-end padding.
Since the WE predicts the scene at the end of the chunk, the gate should weight the later offsets of the chunk more heavily.
At inference, the per-offset probabilities are aggregated into a chunk-level routing score:
\begin{equation}
  S_t=\frac{\sum_{h=0}^{C-1}(h+1)\,p_h}{\sum_{h=0}^{C-1}(h+1)},
  \qquad g_t=\mathbf{1}[S_t>\theta],
  \label{eq:gate}
\end{equation}
where $\theta$ is a routing threshold and $g_t\in\{0,1\}$ denotes the gating decision.
% This linear weighting activates the WE as soon as the end of a chunk reaches a key interval, and deactivates it once the end of the chunk returns to free-space motion.
This weighting gives greater emphasis to key interactions predicted later in the chunk.
% Figure~\ref{fig:teaser} illustrates how the resulting gates route consecutive action chunks during a rollout.

\subsection{Training}
\label{sec:training}

% Hidden: merged into Fig.~\ref{fig:kiwi_architecture}.
% \begin{figure}[t]
%   \centering
%   \includegraphics[width=0.9\linewidth]{fig/fig-masks.pdf}
%   \caption{Attention masks of the two experts. Rows are queries and columns are keys; white cells are masked. $q$, $z$, and $a$ denote the shared tokens $H_t$, the world latent, and the action tokens. The WE never attends to $a$, so world conditioning is one-way. Training supervises both action paths on every observation, and at inference $g_t$ selects one of them.}
%   \label{fig:attn_masks}
% \end{figure}

A single AE should generate plausible actions both with and without world context, so we train both paths on every observation.
Each observation is replicated into several action copies with independent noise.
Half of the copies read the keys and values of the WE, and the other half use the direct-action path.
A single WE forward pass on the noised ground-truth world latent provides both the world-modeling loss and the keys and values for the future-conditioned copies.
Because this split does not depend on the key-interval labels, both paths are trained on the full data distribution.
Each copy is trained with the flow-matching:
\begin{equation}
  \begin{aligned}
    A^{\tau} &= (1-\tau)\,\epsilon_A+\tau A_t,\\
    \mathcal{L}_{A} &= \big\|v_\theta\big(A^{\tau},\tau;\,H_t,s_t,\mathcal{W}_t\big)-(A_t-\epsilon_A)\big\|^2,
  \end{aligned}
  \label{eq:action_loss}
\end{equation}
where $\epsilon_A$ is Gaussian noise, $\mathcal{W}_t=\varnothing$ for direct-action copies, and $\tau$ follows a scaled Beta distribution that favors noisy times.
All copies of an observation share one encoder pass and one WE forward pass.

\begin{table}[t]
    \centering
    \caption{\textbf{RoboTwin 2.0 success rates (\%) over 100 trials per task.}
    E.P. denotes additional embodied robot-action pretraining.
    One checkpoint is trained on 2{,}500 clean-scene trajectories.
    Random denotes evaluation in randomized scenes after training on clean scenes.
    Bold (underlined) entries mark the best (second-best) in each column.}
    \vspace{-0.8em}
    \label{tab:robotwin}
    \small
    \begin{tabular}{lcccc}
        \toprule
        Method & E.P. & Clean & Random & Average \\
        \midrule
        $\pi_0$       & \cmark & 46.42             & 16.34             & 31.38 \\
        $\pi_{0.5}$   & \cmark & 70.66             & 46.00             & 58.33 \\
        4D-WAM        & \cmark & \textbf{81.50}    & 41.80             & 61.65 \\
        GigaBrain-0.7 & \cmark & 66.80             & \textbf{67.92}    & \underline{67.36} \\
        FastWAM       & \xmark & 77.76             & 1.92              & 39.84 \\
        WLA-0         & \xmark & \underline{80.14} & 2.58              & 41.36 \\
        \midrule
        \textbf{Always Off} & \xmark & 75.56 & 53.84             & 64.70 \\
        \textbf{Always On}  & \xmark & 77.90 & \underline{56.56} & 67.23 \\
        \textbf{\method}   & \xmark & 80.06 & 56.34             & \textbf{68.20} \\
        \bottomrule
    \end{tabular}
    \vspace{-0.8em}
\end{table}

The $G$ inference stages (Sec.~\ref{sec:world_cond}) define paired intervals in the world noise schedule and the action time domain $[0,1]$.
During training, we sample the world noise level from its native distribution and identify the stage containing it.
For each future-conditioned copy, we draw $\tau$ from the original action time distribution conditioned on the corresponding action interval.
We set the world stage boundaries so that each stage's selection probability equals the probability mass of its corresponding action interval.
Future-conditioned and direct-action copies therefore retain the same marginal distribution of $\tau$. The derivation is given in Appendix~\ref{sec:paired-noise}.

The total loss is:
\begin{equation}
  \mathcal{L}=\mathcal{L}_{A}+\lambda_W\mathcal{L}_W+\lambda_K\mathcal{L}_{\mathrm{KI}},
  \label{eq:loss}
\end{equation}
where $\lambda_W$ and $\lambda_K$ are loss weights.
The action loss of future-conditioned copies backpropagates through the keys and values into the WE, so the WE learns features that serve action generation as well as future prediction.

\begin{table}[t]
    \vspace{0pt}
    \centering
    \captionof{table}{\textbf{DexJoCo success rate (\%) in the \texttt{rand-obj} setting.}
    Each method is evaluated over 50 episodes per task under three environment seeds,
    for 1,650 episodes in total. Values are reported as mean $\pm$ standard deviation
    across evaluation seeds. Bold (underlined) entries mark the best (second-best) in each column.}
    \vspace{-0.8em}
    \label{tab:dexjoco}
    \small
    \begin{tabular}{lc}
        \toprule
        Method & Success \\
        \midrule
        DP-T              & $28.2 \pm 2.2$ \\
        $\pi_{0.5}$       & $35.0 \pm 2.8$ \\
        WLA-0             & $39.1 \pm 1.9$ \\
        Always On         & $\mathbf{43.3 \pm 1.4}$ \\
        \textbf{\method}  & \underline{$42.8 \pm 1.5$} \\
        \bottomrule
    \vspace{-1.6em}
    \end{tabular}
\end{table}

%% file: sec/4_experiments.tex
\section{Experiments}
\label{sec:experiments}

% Our experiments address four questions.
% (1) How does \method\ compare with VLA and WAM policies on bimanual and dexterous manipulation?
% (2) How much inference cost does routing save, and at what cost in success?
% (3) Which world-modeling components contribute to the policy?
% (4) Does the gain depend on where the WE is used, on the label density, or on KIP itself?

\subsection{Implementation Details}
\label{sec:implementation}

The VLM encodes the current and historical RGB observations, together with the task instruction, into 64 shared tokens.
The WE and the AE each have 28 layers.
The AE reads the shared tokens and the robot state and predicts a 32-step action chunk.
At each layer it may append the WE's projected self-attention keys and values to its own attention memory.
Future RGB, depth, and flow are training targets only.
Each training step runs the WE once.
That pass supplies both the world-modeling loss and the layer-wise keys and values used by the AE.
Each observation is paired with 16 action copies, half on the future-conditioned path and half on the direct-action path (Sec.~\ref{sec:training}).
We use AdamW~\cite{loshchilov2019adamw} with a base learning rate of $5\times10^{-5}$, a cosine schedule with 1{,}000 warm-up steps and a minimum learning rate of $5\times10^{-6}$, weight decay $10^{-8}$, gradient clipping at 1.0, and BF16 mixed precision.
Data, training budgets, and batch sizes are given with each benchmark.
In Eq.~(\ref{eq:loss}), $\lambda_W=0.1$, $\lambda_K=0.005$, and the action term has unit weight.
At inference, the shared tokens are computed once per chunk, and the chunk then takes one of the two paths.
The direct-action path runs the AE for 32 denoising steps.
The future-conditioned path adds 32 WE evaluations, one per denoising stage, and passes their keys and values to the AE.
More details are given in Appendix~\ref{sec:appendix-implementation}.

\subsection{Simulation Environments}
\label{sec:simulation}

\subsubsection{RoboTwin 2.0}
\label{sec:robotwin}

\begin{figure}[!t]
    % \vspace{-1.8em}
\centering
\includegraphics[width=\linewidth]{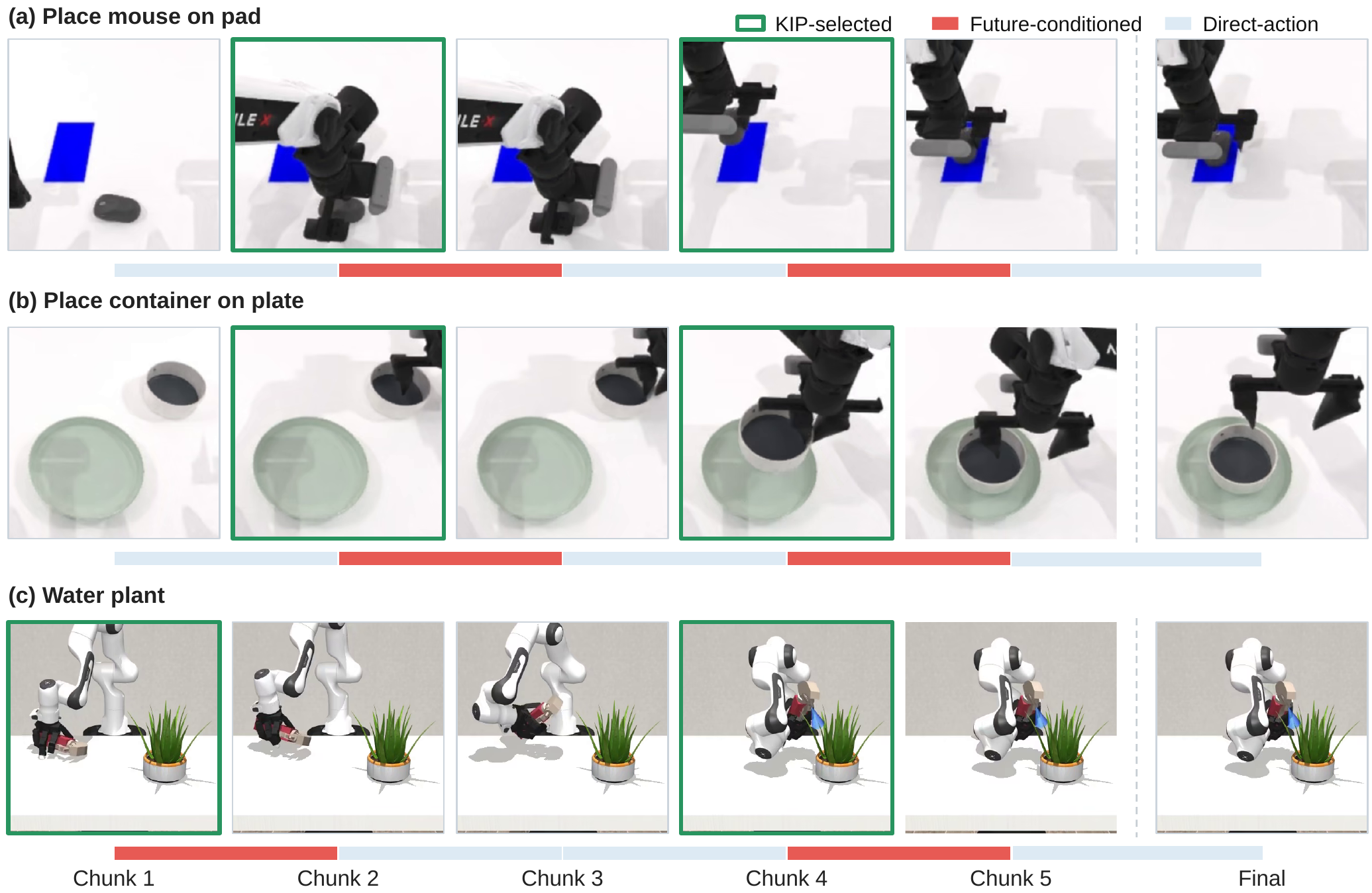}
    \vspace{-1.5em}
\caption{\textbf{Qualitative \method\ rollouts with KIP routing visualization.} Rows (a) and (b) show RoboTwin 2.0 rollouts, and row (c) shows a DexJoCo rollout. Green outlines mark chunks selected by KIP, red bars indicate future-conditioned execution, and light-blue bars indicate direct-action execution. KIP concentrates WE use around key intervals and otherwise routes chunks through the direct-action path.}
\label{fig:kip_routing_examples}
    \vspace{-2em}
\end{figure}

RoboTwin 2.0~\cite{chen2025robotwin} evaluates coordinated bimanual manipulation on 50 simulated tasks and reports clean and domain-randomized scenes separately.
Following the official protocol, we train on the released clean demonstrations only, 2{,}500 trajectories in total, for 100K steps at a global batch size of 448.
\method\ is trained with the Dense labels (Sec.~\ref{sec:kip}).
The same checkpoint is evaluated on clean scenes and on clean-to-randomized transfer.
The baselines split by how they use a world model.
$\pi_0$~\cite{black2025pi0} and $\pi_{0.5}$~\cite{intelligence2025pi05} are VLA policies without one.
WLA-0~\cite{yang2026wla} and FastWAM~\cite{yuan2026fastwam} train with future prediction but drop it at inference; 4D-WAM~\cite{yang20264dwam} aligns policy features with 3D trajectory fields; GigaBrain-0.7~\cite{gigabrain2026} adds a world value model and embodied pretraining.
On one \method\ checkpoint we report three inference settings.
Always On follows the future-conditioned path for every chunk, KIWI leaves the choice to KIP, and Always Off follows the direct-action path for every chunk.
Table~\ref{tab:robotwin} reports success rates averaged over 100 trials per task.
Without additional embodied robot-action pretraining, \method\ reaches an average of 68.20\%, comparable to GigaBrain-0.7, which relies on such pretraining.
The gap widens under domain randomization, where WLA-0 and FastWAM transfer poorly from the same clean training data.
KIWI matches the average success of Always On, and Sec.~\ref{sec:efficiency} examines its cost. Figure~\ref{fig:kip_routing_examples}(a,b) visualizes two RoboTwin 2.0 rollouts, with selected chunks marked.

\subsubsection{DexJoCo}
\label{sec:dexjoco}

DexJoCo~\cite{wang2026dexjoco} is a dexterous-hand benchmark with 11 tasks, six single-arm and five bimanual.
We train one \method\ model jointly on all tasks in the \texttt{rand-obj} setting, which randomizes object placement and table height, using 100 human demonstrations per task (1,100 in total).
Training runs for 60K steps at a global batch size of 256.
Each method is evaluated for 50 episodes per task under three environment seeds, 1,650 episodes in total, against the transformer-based Diffusion Policy (DP-T)~\cite{chi2023diffusionpolicy}, $\pi_{0.5}$, and WLA-0.
Table~\ref{tab:dexjoco} reports mean success rates of $42.8\pm1.5$\% for \method\ and $43.3\pm1.4$\% for Always On, with both above the three baselines.
\method\ obtains this result while activating the WE on 37.6\% of action chunks. 
Figure~\ref{fig:kip_routing_examples} shows a DexJoCo rollout.

\begin{table}[!t]
    % \vspace{-2em}
    \centering
    \caption{\textbf{Efficiency on an H20 GPU.}
    WE Rate (\%) is the fraction of generated action chunks that activate the WE,
    computed from pooled counts across Clean and Random.
    Time (ms/chunk) is the mean inference latency per generated chunk.
    Parentheses indicate the additional latency over Always Off.
    Clean, Random, and Average report success rates (\%).
    For latency and success rates, bold (underlined) entries mark the best (second-best) in each column.}
    \vspace{-0.8em}
    \label{tab:efficiency}
    \small
    \setlength{\tabcolsep}{2.5pt}
    \renewcommand{\arraystretch}{1.18}
    \resizebox{\linewidth}{!}{%
        \begin{tabular}{@{}lccccc@{}}
            \toprule
            Configuration & WE Rate & Time $\downarrow$
            & Clean $\uparrow$ & Random $\uparrow$ & Average $\uparrow$ \\
            \midrule
            $\theta=0.0$ (Always On)  & 100.00 & 630 (+404)
                & 77.90 & \textbf{56.56} & 67.23 \\
            $\theta=0.5$             & 65.22 & 478 (+252)
                & \underline{79.44} & 56.20 & \underline{67.82} \\
            $\theta=0.7$ (KIWI)       & 47.34 & 408 (+182)
                & \textbf{80.06} & \underline{56.34} & \textbf{68.20} \\
            $\theta=0.9$             & 25.23 & \underline{323} (+97)
                & 78.22 & 55.14 & 66.68 \\
            $\theta=1.0$ (Always Off) & 0.00 & \textbf{226} (-)
                & 75.56 & 53.84 & 64.70 \\
            \bottomrule
        \end{tabular}%
    }
    \vspace{-0.8em}
\end{table}

\subsection{Efficiency Analysis}
\label{sec:efficiency}

Table~\ref{tab:efficiency} varies the KIP threshold $\theta$ on the final RoboTwin 2.0 checkpoint.
The value $\theta=0.7$ was selected on an earlier checkpoint and fixed beforehand, so this sweep characterizes the trade-off and is not used for selection (Appendix~\ref{sec:threshold-selection}).
We measure mean latency per generated action chunk on a single NVIDIA H20 GPU at batch size one (Appendix~\ref{sec:inference-measurement}).
At $\theta=0.7$, KIP activates the WE on about half of the chunks and reduces the additional latency by 55\% while matching the success rate of Always On.
Higher thresholds reduce latency further at some cost in success.
Moreover, \method\ and Always Off share the same checkpoint and episodes (Table~\ref{tab:robotwin}).
Both methods execute the same direct-action path until KIP first activates the WE.
Because the checkpoint and all prior computation are identical, the success difference can originate from the chunks where KIP invokes the WE.
% This controlled comparison, evaluated across 50 tasks and 100 trials per task, directly attributes the gain to the key intervals KIP selects.

\begin{table*}[!t]
    \vspace{-2em}
    \centering
    \caption{\textbf{Real-robot results (\%) on four DexHoldem tasks.}
    Each method is evaluated for five trials per task (20 in total).
    SPSR measures completion without scene disruption, TCR counts all
    completions, and DR counts all disrupted trials. Overall pools the
    four tasks. \method{} uses a KIP threshold of $\theta=0.7$.
    Bold marks the best result in each column, including ties.}
    \label{tab:dexholdem}
    \small
    \vspace{-0.8em}
    \setlength{\tabcolsep}{3pt}
    \renewcommand{\arraystretch}{1.1}
    \resizebox{\textwidth}{!}{%
        \begin{tabular}{@{}l*{15}{c}@{}}
            \toprule
            & \multicolumn{3}{c}{Pick up right card}
            & \multicolumn{3}{c}{Put down right card}
            & \multicolumn{3}{c}{Push 50}
            & \multicolumn{3}{c}{Pull 50}
            & \multicolumn{3}{c}{Overall} \\
            \cmidrule(lr){2-4}\cmidrule(lr){5-7}\cmidrule(lr){8-10}
            \cmidrule(lr){11-13}\cmidrule(lr){14-16}
            Method
            & \cellcolor{col1} SPSR $\uparrow$
            & \cellcolor{col1} TCR $\uparrow$
            & \cellcolor{col2} DR $\downarrow$
            & \cellcolor{col1} SPSR $\uparrow$
            & \cellcolor{col1} TCR $\uparrow$
            & \cellcolor{col2} DR $\downarrow$
            & \cellcolor{col1} SPSR $\uparrow$
            & \cellcolor{col1} TCR $\uparrow$
            & \cellcolor{col2} DR $\downarrow$
            & \cellcolor{col1} SPSR $\uparrow$
            & \cellcolor{col1} TCR $\uparrow$
            & \cellcolor{col2} DR $\downarrow$
            & \cellcolor{col1} SPSR $\uparrow$
            & \cellcolor{col1} TCR $\uparrow$
            & \cellcolor{col2} DR $\downarrow$ \\
            \midrule
            WLA-0
            & 40 & 40 & 40
            & 20 & 20 & \textbf{0}
            & 0 & 0 & \textbf{20}
            & \textbf{0} & \textbf{0} & 100
            & 15 & 15 & 40 \\
            \method{}
            & \textbf{100} & \textbf{100} & \textbf{0}
            & \textbf{100} & \textbf{100} & \textbf{0}
            & \textbf{20} & \textbf{40} & 60
            & \textbf{0} & \textbf{0} & \textbf{0}
            & \textbf{55} & \textbf{60} & \textbf{15} \\
            \bottomrule
        \end{tabular}%
    }
    \vspace{-0.8em}
\end{table*}

\begin{figure*}[!t]
\centering
\includegraphics[width=\linewidth]{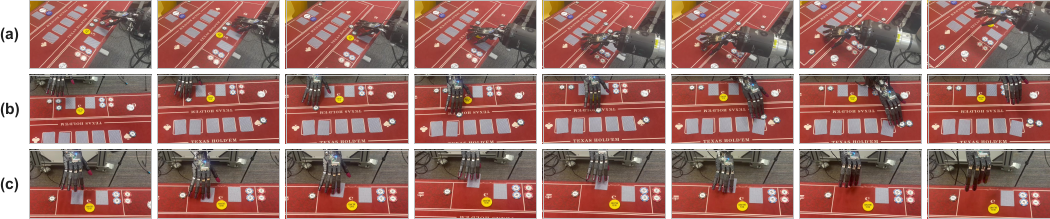}
    \vspace{-1.6em}
\caption{\textbf{\method\ rollouts on real-world DexHoldem tasks.} 
Rows (a, b) show Push 50 in two layouts, and (c) shows Pick up right card. 
% Each row contains eight frames ordered from left to right.
% Row (b) also shows displacement of a neighboring card.
}
    \vspace{-1.2em}
\label{fig:dexholdem-rollouts}
\end{figure*}

\subsection{Real-Robot Evaluation}
\label{sec:dexholdem}

% \textbf{Experimental setup.}
We evaluate four real-world dexterous manipulation tasks from DexHoldem~\cite{chen2026dexholdem}: picking up the right card, putting down the right card, pushing a chip of denomination 50, and pulling a chip of denomination 50.
We follow its hardware and observation configuration, using a ShadowHand mounted on a UR10e arm, RGB observations from top-down, third-person, and wrist cameras, and robot proprioception.
WLA-0 and \method\ are trained jointly on the same 14-task dataset for 30K steps at a global batch size of 256.
We evaluate \method\ with a KIP threshold of $\theta=0.7$ and run five trials per task and method, giving 20 trials per method.
% \textbf{Evaluation metrics.}
Following DexHoldem, we distinguish scene-preserving successes (SP), disruptive completions (DC), scene-preserving failures (TF), and disruptive failures (DF).
With $N=\mathrm{SP}+\mathrm{DC}+\mathrm{TF}+\mathrm{DF}$, we report scene-preserving success rate $\mathrm{SPSR}=\mathrm{SP}/N$, task completion rate $\mathrm{TCR}=(\mathrm{SP}+\mathrm{DC})/N$, and disruption rate $\mathrm{DR}=(\mathrm{DC}+\mathrm{DF})/N$.
DR counts scene disruption regardless of task completion.
Overall rates pool all 20 trials per method.
% , equivalently averaging the four task rates because their trial counts are equal.
% \textbf{Results.}
% \method\ reaches 55\% scene-preserving success and 60\% task completion across the four tasks (Table~\ref{tab:dexholdem}), compared with 15\% for both metrics with WLA-0.
% Its overall disruption rate is 15\% versus 40\% for WLA-0.
% Both card tasks complete without scene disruption under \method.
% On Push 50, \method\ completes two of five trials, one of them with scene disruption, while WLA-0 completes none.
% Its disruption rate on this task is nevertheless higher than that of WLA-0 (60\% versus 20\%).
% Neither method completes Pull 50, but \method\ preserves the scene in all five attempts while WLA-0 disrupts it in every case.
\method\ reaches 55\% SPSR and 60\% TCR across the four tasks, compared with 15\% for both metrics with WLA-0, and reduces DR from 40\% to 15\% (Table~\ref{tab:dexholdem}).
It succeeds in all ten card-task trials without scene disruption.
On Push 50, \method\ completes two of five trials while WLA-0 completes none, although its DR is higher (60\% versus 20\%).
Neither method completes Pull 50, but \method\ preserves the scene in all five attempts while WLA-0 disrupts it in every case.
% disrupts no trial, while WLA-0 disrupts all five.

\subsection{Ablations}

\subsubsection{World Modeling Components}
\label{sec:world-modeling-ablation}

\begin{table}[t]
    \centering
    \caption{\textbf{World-modeling, routing, and inference-step ablations on RoboTwin 2.0.}
    Values are success rates (\%).
    Bold (underlined) entries mark the best (second-best) in each column.}
    \label{tab:world-modeling-ablation}
    \vspace{-0.8em}
    \small
    \setlength{\tabcolsep}{5pt}
    \begin{tabular}{lccc}
        \toprule
        Variant & Clean & Random & Average \\
        \midrule
        \textit{w/o Depth--Flow} & \textbf{80.24} & 33.60          & 56.92 \\
        \textit{w/o WEKV} & 75.18             & 39.42             & 57.30 \\
        \textit{w/ WE12}  & 76.04             & 53.54             & 64.79 \\
        % \textit{w/ WE12 KIWI} & 76.47 & 53.29 & 64.88 \\
        \midrule
        Always On         & 77.90             & \textbf{56.56}    & \underline{67.23} \\
        Always Off        & 75.56             & 53.84             & 64.70 \\
        \method{}         & \underline{80.06} & \underline{56.34} & \textbf{68.20} \\
        \bottomrule
    \end{tabular}
    \vspace{-1em}
\end{table}

Table~\ref{tab:world-modeling-ablation} ablates world supervision, world-feature conditioning, and the number of WE evaluations on RoboTwin 2.0.

\textbf{World supervision.}
The \textit{w/o Depth--Flow} variant is trained from scratch with future-RGB supervision only and is evaluated with the WE on, as in Always On.
Adding depth and flow mainly improves the Random setting, with a small decrease on Clean.
Geometric and motion supervision may reduce the WE's dependence on scene appearance.

\textbf{World-feature conditioning.}
The \textit{w/o WEKV} variant keeps the world losses but withholds world keys and values (WEKV) from the AE during training and inference.
We compare it with Always Off, which is trained with WEKV but does not use it at test time, so both rows share the same inference path.
Always Off performs better, mainly under randomization, suggesting that training with world conditioning also benefits chunks that skip the WE.
It suggests that WEKV lets the action loss shape the shared encoder and the AE jointly with the world loss (Sec.~\ref{sec:training}).

\textbf{Uniformly reduced World Expert computation.}
To compare selective routing against uniform compute reduction, we train a variant with 12 WE evaluations per future-conditioned chunk while keeping all other settings fixed.
Although the \textit{Always On, WE12} variant lowers per-chunk latency by 36.8\% (to 398\,ms) relative to Always On, its average success drops by 2.44 points to 64.79\%, lagging behind the latency-matched \method (408\,ms, 68.20\%) by 3.41 points.
% Applying KIWI routing to the 12-step model (\textit{w/ WE12 KIWI}, 47.52\% activation) yields virtually no gain (64.88\%),
% This suggests that under-denoised world features add little beyond the world-aware shared tokens $H_t$.
Fewer denoising steps may limit the additional information that world features provide beyond the shared tokens $H_t$.
Thus, at a comparable latency budget, temporal sparsity through selective gating is more effective than uniformly truncating the World Expert across all chunks.

\begin{table}[t]
    \centering
    \caption{\textbf{WE routing ablation on RoboTwin 2.0 using the same checkpoint.}
    WE Rate (\%) is the measured fraction of action chunks that activate the WE.
    Clean, Random, and Average report success rates (\%) aggregated as in
    Table~\ref{tab:robotwin}. Random denotes clean-to-randomized evaluation.
    Bold (underlined) entries mark the best (second-best) in each column.}
    \label{tab:routing-ablation}
    \vspace{-0.3cm}
    \small
    \setlength{\tabcolsep}{3.5pt}
    \begin{tabular}{lcccc}
        \toprule
        Routing & WE Rate & Clean & Random & Average \\
        \midrule
        Random, $p=0.5$        & 49.63 & 77.58             & 53.94             & 65.76 \\
        Periodic, alternating & 50.11 & \underline{77.96} & \underline{54.32} & \underline{66.14} \\
        KIP, $\theta=0.7$      & 47.34 & \textbf{80.06}    & \textbf{56.34}    & \textbf{68.20} \\
        \bottomrule
    \end{tabular}
    \vspace{-0.4cm}
\end{table}

\begin{table*}[t]
    \centering
    \caption{\textbf{Router and annotation ablations on five RoboTwin 2.0 tasks,
    with 50 episodes per task and setting.}
    C and R denote Clean and Random success rates (\%), and Avg is the
    arithmetic mean of the five Clean and five Random task rates.
    WE Rate (\%) is the fraction of generated chunks that activate the WE.
    Always On and Always Off use the future-conditioned and direct-action
    paths, respectively. Bold (underlined) entries mark the best (second-best) in each column, including ties.}
    \label{tab:density-ablation}
    \vspace{-0.8em}
    \small
    \setlength{\tabcolsep}{4pt}
    \begin{tabular*}{\textwidth}{@{\extracolsep{\fill}}lcccccccccccc@{}}
        \toprule
        & & \multicolumn{2}{c}{\shortstack{Click\\alarm clock}}
        & \multicolumn{2}{c}{\shortstack{Dump bin\\into big bin}}
        & \multicolumn{2}{c}{\shortstack{Hang\\mug}}
        & \multicolumn{2}{c}{\shortstack{Open\\laptop}}
        & \multicolumn{2}{c}{\shortstack{Pick diverse\\bottles}} & \\
        \cmidrule(lr){3-4}\cmidrule(lr){5-6}\cmidrule(lr){7-8}
        \cmidrule(lr){9-10}\cmidrule(lr){11-12}
        Variant & WE Rate & C & R & C & R & C & R & C & R & C & R & Avg \\
        \midrule
        Always On & 100.00
            & \textbf{100} & \textbf{94}
            & 90 & 80
            & \underline{20} & \textbf{10}
            & \textbf{92} & \textbf{92}
            & 70 & 42 & 69.00 \\
        \midrule
        KIP, Dense labels & 50.57
            & \textbf{100} & \textbf{94}
            & \underline{94} & \underline{82}
            & \underline{20} & \textbf{10}
            & \textbf{92} & \underline{90}
            & \underline{74} & \textbf{46} & 70.20 \\
        KIP, Medium labels & 49.16
            & \textbf{100} & \textbf{94}
            & \underline{94} & 80
            & \underline{20} & \textbf{10}
            & \textbf{92} & \underline{90}
            & \textbf{76} & \underline{44} & 70.00 \\
        KIP, Sparse labels & 43.65
            & \textbf{100} & \underline{92}
            & 92 & 80
            & \underline{20} & \underline{8}
            & \underline{90} & 88
            & 72 & \underline{44} & 68.60 \\
        \midrule
        GPT-6.1 Sol & 60.19
            & \textbf{100} & \textbf{94}
            & \textbf{96} & \underline{82}
            & \textbf{22} & \textbf{10}
            & \textbf{92} & \textbf{92}
            & \underline{74} & \textbf{46} & \textbf{70.80} \\
        GPT-6 Astra & 55.82
            & \textbf{100} & \textbf{94}
            & \textbf{96} & \textbf{84}
            & \underline{20} & \textbf{10}
            & \underline{90} & \underline{90}
            & \textbf{76} & \underline{44} & \underline{70.40} \\
        Claude Opus 5.5 & 94.32
            & \textbf{100} & \underline{92}
            & 92 & \underline{82}
            & \underline{20} & \underline{8}
            & \textbf{92} & \textbf{92}
            & 72 & \textbf{46} & 69.60 \\
        Gripper change & 24.83
            & \textbf{100} & \underline{92}
            & 88 & 76
            & \underline{20} & \underline{8}
            & 88 & 84
            & \underline{74} & \underline{44} & 67.40 \\
        \midrule
        Always Off & 0.00
            & \underline{98} & 88
            & 84 & 68
            & \textbf{22} & 6
            & 82 & 78
            & 62 & 38 & 62.60 \\
        \bottomrule
    \end{tabular*}
    \vspace{-0.8em}
\end{table*}

\subsubsection{Routing Policy}
\label{sec:routing-ablation}

Table~\ref{tab:routing-ablation} keeps the RoboTwin 2.0 checkpoint fixed and changes only the rule that turns the WE on.
Random routing activates the WE for each chunk with probability $p=0.5$, and periodic routing alternates between the two paths, so both use a WE rate similar to KIP.
KIP achieves a higher average success rate than both controls.
At a similar WE budget, the choice of chunks therefore affects performance.

\subsubsection{Annotation Density and Alternative Routers}
\label{sec:density-ablation}

Table~\ref{tab:density-ablation} restricts the comparison to five RoboTwin 2.0 tasks, with 50 episodes per task and setting.
The VLM encoder and both experts are fixed across these comparisons.
For annotation density, we fine-tune KIP alone on nested Dense, Medium, and Sparse labels covering 51.5\%, 45.3\%, and 34.4\% of demonstration frames (Sec.~\ref{sec:annotation}).
For alternative routers, zero-shot multimodal models (GPT-6.1 Sol~\cite{openai2026gpt61sol}, GPT-6 Astra~\cite{openai2026gpt6astra}, and Claude Opus 5.5~\cite{anthropic2026claudeopus55}) receive the task instruction and the same RGB observations and decide whether the next chunk uses the WE.
% And a gripper heuristic activates the WE after either gripper changes its open or closed state.
The gripper heuristic activates the WE whenever either gripper changes its open or closed state.

\textbf{Annotation density.}
Dense and Medium labels perform similarly, while Sparse labels lower both the WE rate and success.
All three remain above Always Off, and Dense is comparable to Always On while skipping the WE on about half of the chunks.
This trend suggests that once the labels cover the key intervals, further annotation adds little, while removing too many frames may drop chunks that benefit from the WE.

\textbf{Alternative routers.}
GPT-6.1 Sol and GPT-6 Astra reach success rates similar to KIP with higher WE rates, while Claude Opus 5.5 activates the WE on most chunks and behaves close to Always On.
The gripper heuristic uses the WE least and has lower success, possibly because a past gripper change does not anticipate alignment or constrained motion.
These results suggest that the routing signal can be recovered by general-purpose models, while KIP obtains it from tokens already computed by the policy, without an external model call.

%% file: sec/5_limitations.tex
\section{Conclusion}
We presented \method, a robot policy in which a lightweight predictor decides for each action chunk whether to run a World Expert supervised with future depth and flow.
On RoboTwin 2.0, \method\ achieves success comparable to always running the World Expert while reducing its added latency by about half, and on DexJoCo its success is comparable to Always On.
On four real-world DexHoldem tasks, it reaches 55\% scene-preserving success, compared with 15\% for WLA-0.
Our routing ablations suggest that the choice of chunks affects success at comparable WE invocation rates.
When used as routers, zero-shot multimodal models reach success comparable to KIP but require an external model call for every chunk, while KIP decides from tokens that the policy already computes.
More broadly, the routing decision need not be limited to two paths within one model.
A general-purpose LLM agent could act as a high-level controller that assigns each segment of a rollout to a suitable policy, for example a fast VLA for free-space motion and a WAM for key intervals.

\textbf{Limitations.}
The real-robot evaluation covers four DexHoldem tasks with five trials per method and task.
\method\ is supervised with visually annotated key intervals involving contact or fine-grained interaction, which serve as a proxy for when world computation is useful rather than a measurement of its benefit at a given state.
% Moreover, \method\ makes only a binary routing decision per chunk, and the WE does not condition on candidate actions, so the policy cannot estimate or compare the value of alternative actions.
Datasets with tactile or force measurements could provide a more direct signal of contact change and thus more reliable key-interval labels.
Beyond better labels, a promising direction is to replace the binary gate with a value estimate of world computation, learned from its measured effect on task outcomes.
Conditioning the WE on candidate actions could further let the policy select among them by their predicted consequences, as in model-based planning.

% Depth estimates and image-plane flow provide partial, noisy descriptions of a scene transition.
% They do not represent a complete metric future scene, and the WE does not condition on an AE candidate action.
% The current model therefore cannot use its world path to compare the consequences of alternative action candidates.
% Training also differs from inference: action copies read features from one noised future target during learning, whereas execution reads features from a generated trajectory.

% KIP's v1 labels identify visually annotated interaction intervals.
% They are proxies for routing, without physical contact measurements or direct supervision of the value of world computation.
% The historical pilot uses one training seed, and its success and timing panels do not establish the benefit of this cue against budget controls.
% Current balanced WE32, matched-budget comparisons, and real-robot evaluation remain incomplete in this draft.

%% file: sec/6_llm_usage.tex
\section*{LLM Usage Statement}

The authors take full responsibility for all content in this submission. OpenAI Codex
(ChatGPT/GPT) was used to provide reviewer-style feedback on the full manuscript
and to assist with source-code inspection, organization of author-provided
experiment records, literature lookup, and the drafting, editing, and refinement
of author-produced material in the Introduction, Related Work, Method, and
experimental sections, as well as associated figure and diagram descriptions.
These uses were limited to assisting with author-produced content. The authors
made the final decisions about the research ideas,
hypotheses, claims, conclusions, implementation, experiments, citations, and
visual materials, and reviewed and verified the resulting text and technical
content.

GPT-6.1 Sol was used as the multimodal model in the KIP interaction-interval
annotation pipeline. Given demonstration videos and task instructions, it
produced frame-level interaction-interval annotations that were used as
supervision for KIP. The authors are responsible for the resulting annotations
and their use and reporting in this paper.

For the alternative-router experiments, GPT-6.1 Sol, GPT-6 Astra, and Claude
Opus 5.5 were used as zero-shot multimodal routers. Given the task instruction
and RGB observations, each model produced a per-chunk decision to use the
World Expert or the direct-action path. The authors are responsible for the
experimental protocol, evaluation, analysis, and reporting of these model
outputs.

%% file: sec/X_suppl.tex
\clearpage
\setcounter{page}{1}
\twocolumn[{%
\renewcommand\twocolumn[1][]{#1}%
\maketitlesupplementary
}]
\appendix

% \begin{table}[t]
% \centering
% \caption{\textbf{World supervision and test-time computation.}
% KIWI learns when to invoke world computation.}
% \label{tab:kiwi_method_comparison}
% \small
% \setlength{\tabcolsep}{5pt}
% \renewcommand{\arraystretch}{1.2}
% \resizebox{\linewidth}{!}{%
% \begin{tabular}{lll}
% \toprule
% \textbf{Method} & \textbf{World supervision} & \textbf{Test-time computation} \\
% \midrule
% $\pi_{0.5}$~\cite{intelligence2025pi05} & None & Direct actions \\
% Fast-WAM~\cite{yuan2026fastwam} & RGB video & Off by default; optional modes \\
% WLA-0~\cite{yang2026wla} & Subgoal RGB & Off by default; optional modes \\
% DiT4DiT~\cite{ma2026dit4dit} & RGB video & Feature pass per chunk \\
% 4D-WAM~\cite{yang20264dwam} & 3D trajectories & Inherits base WAM \\
% GigaBrain-0.7~\cite{gigabrain2026} & RGB + progress & Subgoal conditioning \\
% GlanceWAM~\cite{wang2026glancewam} & RGB lookahead & Periodic latent refresh \\
% \midrule
% \rowcolor{green!7}
% \textbf{KIWI (ours)} & \textbf{RGB + depth + flow}
% & \textcolor{green!35!black}{\textbf{Learned per-chunk gating}} \\
% \bottomrule
% \end{tabular}
% }
% \end{table}

\begin{figure*}[t]
\centering
\includegraphics[width=0.9\textwidth]{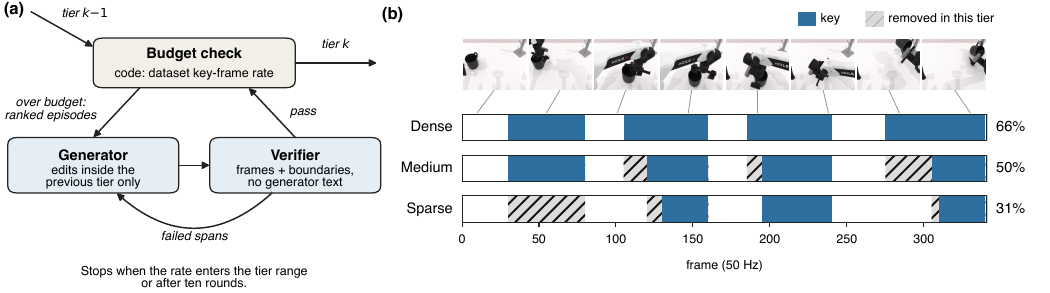}
\caption{\textbf{Budget-constrained annotation.} (a) The dataset budget is checked before each round; the Generator and Verifier propose and review intervals in separate contexts. (b) Three nested label tiers on a \texttt{hanging\_mug} demonstration (341 frames). Hatching marks removals from the preceding tier. Rates refer to this episode, while the budget is enforced across the dataset.}
\label{fig:annotation-loop}
\end{figure*}

\section{Model Implementation Details}
\label{sec:appendix-implementation}

\subsection{Initialization and Training Configuration}
\label{sec:appendix-initialization}

We initialize the multimodal backbone from the RynnBrain checkpoint and both the World Expert (WE) and VAE from the 64-channel variant of the Sana-600M checkpoint~\cite{xie2024sana}, without additional robot-action pretraining.
The standard Sana transformer reads and predicts 32 latent channels.
The 64-channel variant widens only its input patch embedding and output projection to 64 channels: the first 32 channels keep the pretrained weights, the added 32 are zero-initialized, and all other weights are unchanged.
% At initialization the auxiliary channels therefore do not alter the pretrained RGB pathway, and we load this checkpoint without further changes to the interface.
The Action Expert (AE) and WE each contain 28 transformer layers.
In the default configuration, the model uses 64 shared tokens, a 32-step action chunk ($C=32$), 32 AE denoising steps, and 32 WE evaluations per future-conditioned chunk.
The VAE remains frozen during training, while the visual and language components of the multimodal backbone, the connector, the WE, and the AE are trainable.

\subsection{Key-Interval Predictor}
\label{sec:appendix-kip}

KIP reads the last-layer hidden states of the 64 query tokens, a $64\times2048$ feature that the VLM already computes for the two experts.
It applies LayerNorm and a linear projection, followed by one pre-norm Transformer encoder layer.
After a second LayerNorm, the 64 tokens are flattened and a linear layer outputs 32 logits, one per action offset in the chunk.
The head has 1.58M parameters.
% The robot state is an input to the AE only and is not read by KIP.
In the main experiments KIP is trained jointly with the policy using the masked per-offset binary cross-entropy of Eq.~(\ref{eq:ki_loss}), without positive-class reweighting.
At inference, the sigmoid probabilities are combined with the weights $h+1$ of Eq.~(\ref{eq:gate}), and the WE is enabled under the strict inequality $S_t>\theta$.

\subsection{World-Target Encoding and Latent Layout}
\label{sec:world-target}

The WE predicts a future RGB target together with an auxiliary depth--flow target. 
We resize the RGB target to $512\times512$ using aspect-ratio-preserving padding, and normalize pixel values to $[-1,1]$. 
The auxiliary target undergoes the same spatial padding to preserve pixel-level alignment with the RGB target.
For metric depth $D$, we clip values to $[d_{\min},d_{\max}]=[0.1,4.0]$ meters and apply a logarithmic map:
\[
\widetilde D
=2\frac{\log_2(D/d_{\min})}{\log_2(d_{\max}/d_{\min})}-1.
\]
The map sends $d_{\min}$ to $-1$ and $d_{\max}$ to $+1$. Depth padding uses $d_{\min}$.
We express horizontal and vertical flow relative to image width and height, respectively, then rescale both components and clip them to $[-1,1]$.
The auxiliary image contains normalized depth, horizontal flow, and vertical flow in its three channels. Padded flow regions are assigned zero displacement.
% We denote this auxiliary image by $Q_{t+C}$.

% Both targets are encoded independently using the same frozen VAE encoder $\mathcal{E}$:
% \[
% \begin{aligned}
% Z_{\mathrm{rgb}}&=\mathcal{E}(I_{t+C}),&
% Z_{\mathrm{aux}}&=\mathcal{E}(Q_{t+C}),\\
% Z_t&=\operatorname{Concat}_{c}(Z_{\mathrm{rgb}},Z_{\mathrm{aux}}).
% \end{aligned}
% \]
% Each VAE encoding produces 32 latent channels, so the concatenated target $Z_t$ has 64 channels, matching the 64-channel interface of the WE checkpoint (Sec.~\ref{sec:appendix-initialization}) without an additional channel projection. The RGB block occupies the first 32 channels, which carry the pretrained Sana weights. When an ablation setting omits one target modality, its corresponding latent block is zero-filled before concatenation, preserving a unified input layout for the WE.

\subsection{Paired World--Action Noise and Time Distributions}
\label{sec:paired-noise}

The WE and AE retain their native flow-matching parameterizations. Given a target world latent $Z$ and a target action chunk $A$, we construct:
\[
Z^\sigma=(1-\sigma)Z+\sigma\epsilon_W,
\qquad
A^\tau=(1-\tau)\epsilon_A+\tau A,
\]
with independent noise samples $\epsilon_W,\epsilon_A\sim\mathcal{N}(0,I)$, yielding velocity targets $\epsilon_W-Z$ and $A-\epsilon_A$, respectively. We couple the two time variables by quantile position rather than by enforcing $\sigma=1-\tau$.

The AE time is sampled as $\tau=s(1-B)$, where $B\sim\operatorname{Beta}(1.5,1)$ and $s=0.999$. Its cumulative distribution function and inverse are:
\[
F_A(\tau)=1-\left(1-\frac{\tau}{s}\right)^{3/2},
\qquad
F_A^{-1}(p)=s\left[1-(1-p)^{2/3}\right].
\]
Consequently, $U_A=F_A(\tau)$ is uniformly distributed on $[0,1)$. Let $K$ denote the number of AE denoising steps and $G$ the number of WE evaluations per future-conditioned chunk, with $K=32$ in our experiments. We define:
\[
e_j=\min\left(\frac{j}{G},s\right),
\qquad
b_j=F_A(e_j),
\qquad j=0,\ldots,G,
\]
with $b_0=0$ and $b_G=1$. During training, $U_W\sim\mathcal{U}[0,1)$ selects group $J=j$ when $b_j\leq U_W<b_{j+1}$. In the future-conditioned path, the AE samples $U_A\sim\mathcal{U}[b_J,b_{J+1})$ and sets $\tau=F_A^{-1}(U_A)$. Because the intervals partition $[0,1)$, this conditional sampling preserves the marginal distribution of $\tau$ without importance weighting.

At inference, we partition the $K$ AE steps into $G$ consecutive groups:
\[
\begin{aligned}
j(k)&=\left\lfloor\frac{kG}{K}\right\rfloor,
&&k=0,\ldots,K-1,\\
k_j&=\left\lceil\frac{jK}{G}\right\rceil,
&&j=0,\ldots,G.
\end{aligned}
\]
Group $j$ contains AE steps $k_j,\ldots,k_{j+1}-1$ and shares the keys and values from one WE evaluation at its start. For the 12-evaluation ablation ($K=32$, $G=12$), the group sizes follow the pattern $(3,3,2)$, repeated four times. The corresponding WE scheduler index is:
\[
i_j=\lfloor N b_j\rfloor,
\qquad
\sigma_j=S_{i_j},
\qquad
\widetilde{t}_j=T_{i_j},
\]
where $N$ is the number of native WE scheduler steps, and $S_i$ and $T_i$ denote its noise coefficients and diffusion timesteps, respectively. The world latent is updated across the actual scheduler interval:
\[
Z_{j+1}=Z_j+(\sigma_{j+1}-\sigma_j)\widehat v_W(Z_j,\widetilde{t}_j),
\qquad
\sigma_G=0.
\]
Here $\widehat v_W$ denotes the WE velocity prediction. Training requires a single WE forward pass per observation, while a future-conditioned inference chunk performs $G$ WE evaluations.

\subsection{Inference Measurement}
\label{sec:inference-measurement}

We measure latency on a single NVIDIA H20 GPU at batch size one in BF16, with compiled AE and WE execution.
Warm-up uses three calls per fixed-path configuration; gated inference uses three calls each with forced-on, forced-off, and KIP routing.
The random state and observation history are restored after warm-up.
CUDA synchronization brackets each measurement, from observation preprocessing through policy inference and action denormalization to CPU action outputs.
Timing excludes model loading, warm-up, inter-process communication, simulation, and rendering.

Mean latency is the total inference time divided by the number of timed chunks.
WE invocation rate is the number of WE-enabled chunks divided by all generated chunks in the corresponding evaluation.
Both include successful and failed episodes and partially executed final chunks.

\subsection{Routing Threshold Selection}
\label{sec:threshold-selection}

The routing threshold was fixed at $\theta=0.7$ before the 50-task evaluation
of the final model. We chose it by average success in a coarse sweep over
$\theta\in\{0.5,0.6,0.7,0.8,0.9\}$, using an earlier development checkpoint on
the five-task subset of Sec.~\ref{sec:density-ablation}, and kept it unchanged
for all benchmarks, including DexJoCo and DexHoldem, without benchmark-specific
tuning. The sweep in Table~\ref{tab:efficiency} is run afterwards on
the final checkpoint to characterize the resulting success--latency trade-off.

\section{Budget-Constrained Annotation}
\label{sec:annotation}
\subsection{Generator--Verifier Loop}

\begin{table}[t]
\centering
\caption{\textbf{Label tiers across the 250 demonstrations (48{,}997 frames) of the five tasks evaluated in Sec.~\ref{sec:density-ablation}.} Medium is a frame-level subset of Dense, and Sparse is a subset of Medium.}
\label{tab:annotation-tiers}
\small
\setlength{\tabcolsep}{4pt}
\begin{tabular}{lccc}
\toprule
Tier & Range (\%) & Key frames & Key (\%) \\
\midrule
Dense & $[50, 60)$ & 25{,}236 & 51.5 \\
Medium & $[40, 50)$ & 22{,}196 & 45.3 \\
Sparse & $[30, 40)$ & 16{,}839 & 34.4 \\
\bottomrule
\end{tabular}
\end{table}

The Dense labels that supervise KIP in all main experiments come from a single labeling pass over the demonstrations.
For the label-density ablation, a budget-constrained generator--verifier loop~\cite{huang2026medvlsynther} refines these labels into the nested Medium and Sparse tiers.

% \subsection{Protocol}
% \label{sec:annotation-protocol}

Let $Y_k$ denote the binary frame labels of tier $k$ over the whole dataset, and $\rho(Y_k)$ the fraction of frames labeled as key.
Each refinement tier $k$ has a budget range $[\ell_k, u_k)$ and must be nested in the previous tier, $Y_k \subseteq Y_{k-1}$.
The budget is defined on the dataset and not on single episodes, since tasks differ in how much of an episode involves contact.
One round of the loop, shown in Fig.~\ref{fig:annotation-loop}(a), has three steps.

\begin{enumerate}
\item \emph{Budget check.} We compute the dataset-wide key-frame rate $\rho$. If $\rho\geq u_k$, episodes whose individual key-frame rates exceed $u_k$ are ranked and selected as refinement candidates.
\item \emph{Generation.} For each candidate episode, a multimodal LLM (GPT-6.1 Sol~\cite{openai2026gpt61sol}) receives the 10\,FPS main-camera image sequence, the task instruction, and the interval boundaries from the previous tier. It may retain, shrink, split, or remove existing intervals, but cannot introduce frames outside them.
\item \emph{Verification.} An independent model call receives the image sequence and proposed boundaries without access to the generator's explanations. It returns either a pass or a list of visually unsupported intervals, which are then returned to the generator for revision.
\end{enumerate}

The loop terminates once $\rho$ falls within $[\ell_k, u_k)$ or after ten rounds.
The budget determines which episodes are revisited, while interval modifications follow the fine-interaction definition and the verifier does not receive the budget.
We verify nesting, index alignment, and frame counts programmatically.
Table~\ref{tab:annotation-tiers} summarizes the three tiers on the five RoboTwin 2.0~\cite{chen2025robotwin} tasks used in Sec.~\ref{sec:density-ablation}.

\paragraph{Temporal alignment.}
For RoboTwin 2.0 ($f_s=50$\,Hz), we map intervals from the 10\,FPS annotation sequence to the native action grid.
Each interval $[s,e)$, expressed in seconds from the episode start, labels source indices
\[
  i=\lfloor f_s s\rfloor,\ldots,\lceil f_s e\rceil-1.
\]
Taking their union yields the binary sequence $\bar y_i$.
For a chunk starting at $t$, the KIP targets are $y_h=\bar y_{t+h}$, $h=0,\ldots,C-1$; $\mathcal M$ excludes episode-end padding according to the action mask.

\begin{figure}[t]
\centering
\includegraphics[width=\linewidth]{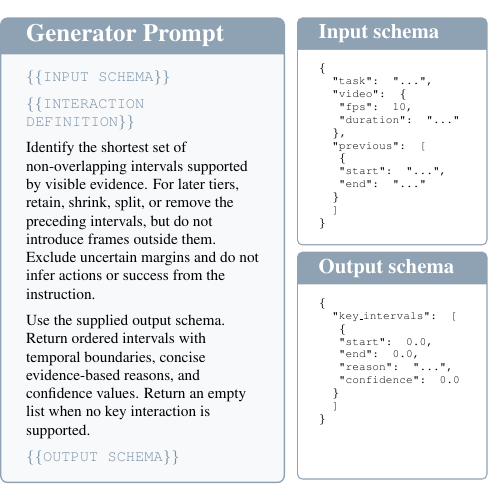}
\caption{\textbf{Generator prompt template for offline key-interaction annotation.} The prompt combines a shared interaction-definition placeholder with structured input and output schemas.}
\label{fig:generator-prompt}
\end{figure}

\subsection{Prompt Templates}
\label{sec:prompt-templates}

The annotation pipeline uses three role-specific prompt templates.
The Generator proposes key-interaction intervals, the Verifier independently checks their visual support, and the Scorer predicts whether the next action chunk should follow the future-conditioned path.
All three prompts use the shared interaction definition below.
The Generator and Verifier receive the 10\,FPS main-camera sequence, whereas the Scorer receives only the task instruction and the four RGB observations available to the policy at inference time.

\paragraph{Shared interaction definition.}
A key interaction is a segment that requires fine control or monitoring for contact or manipulation.
It includes contact or alignment immediately preceding contact or manipulation, grasp establishment, constrained manipulation, handover, controlled release, and active stabilization.
Free-space approach, retreat, idle motion, transport, and alignment without imminent contact or manipulation are non-key.
Ordinary lifting or translation after grasp establishment is non-key unless active stabilization or contact-dependent control is required.
This definition is inserted verbatim into all three prompts.

\paragraph{Generator prompt.}
The complete draft template, including its input and output schemas, is shown in Fig.~\ref{fig:generator-prompt}.
For the first tier, the Generator identifies intervals directly; for later tiers, it edits only the intervals supplied from the preceding tier.

\begin{figure}[t]
\centering
\includegraphics[width=\linewidth]{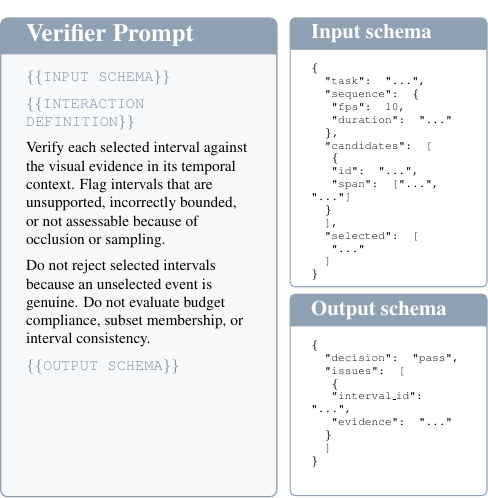}
\caption{\textbf{Verifier prompt template for independent validation of proposed key-interaction intervals.} The prompt separates visual support checking from budget and subset decisions through structured inputs and outputs.}
\label{fig:verifier-prompt}
\end{figure}
\paragraph{Verifier prompt.}
As shown in Fig.~\ref{fig:verifier-prompt}, the Verifier receives the complete image sequence, the task instruction, and the proposed interval boundaries in an independent context.
It does not receive the Generator's explanations, confidence values, priority scores, or the dataset budget.

\begin{figure}[t]
\centering
\includegraphics[width=\linewidth]{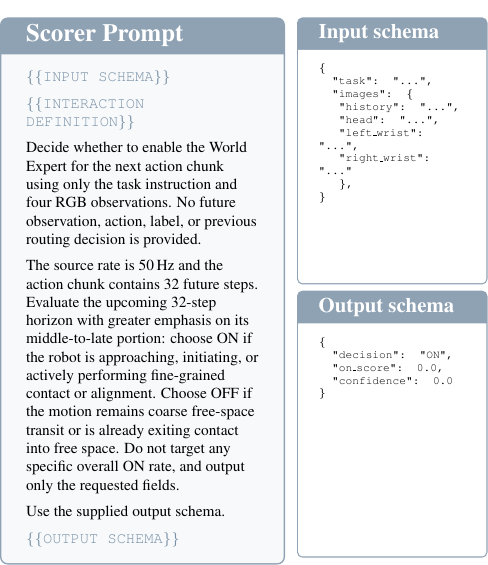}
\caption{\textbf{Scorer prompt template for online zero-shot future-conditioned routing.} The prompt maps the task instruction and four RGB observations to a chunk-level World Expert decision with a structured output.}
\label{fig:scorer-prompt}
\end{figure}
\paragraph{Scorer prompt.}
The Scorer is used only in the zero-shot routing ablation.
As shown in Fig.~\ref{fig:scorer-prompt}, it receives the task instruction and four RGB observations: one historical head-camera image and the current head, left-wrist, and right-wrist views.

\section{Per-Task Results}
\label{sec:per-task-results}

\subsection{RoboTwin 2.0}
\label{sec:robotwin-per-task}

Table~\ref{tab:robotwin-per-task} reports success rates on all 50 RoboTwin 2.0 tasks~\cite{chen2025robotwin}.
The three \method\ configurations share a checkpoint. The remaining results are taken from the official leaderboard.

% Values transcribed by task name from kiwi_pertask.csv and robotwin2_pertask_raw.csv.
\begin{table*}[t]
\centering
\caption{\textbf{Per-task success rates (\%) on RoboTwin 2.0.} Clean and Rand. denote clean-to-clean and clean-to-randomized evaluation, respectively. Bold marks the best result for each task and setting, including ties. The Average row is the unweighted mean over all 50 tasks.}
\label{tab:robotwin-per-task}
\scriptsize
\setlength{\tabcolsep}{2.5pt}
\renewcommand{\arraystretch}{0.95}
\resizebox{\textwidth}{!}{%
\begin{tabular}{l*{16}{c}}
\toprule[0.5mm]
\textbf{Task}
& \multicolumn{2}{c}{\textbf{\method}}
& \multicolumn{2}{c}{\textbf{Always On}}
& \multicolumn{2}{c}{\textbf{Always Off}}
& \multicolumn{2}{c}{\boldmath$\pi_0$}
& \multicolumn{2}{c}{\boldmath$\pi_{0.5}$}
& \multicolumn{2}{c}{\textbf{4D-WAM}}
& \multicolumn{2}{c}{\textbf{GigaBrain-0.7}}
& \multicolumn{2}{c}{\textbf{FastWAM}} \\[2pt]
& Clean & Rand. & Clean & Rand. & Clean & Rand. & Clean & Rand. & Clean & Rand. & Clean & Rand. & Clean & Rand. & Clean & Rand. \\
\midrule
\textit{Adjust Bottle} & 95 & 66 & 93 & 69 & 90 & 69 & 90 & 56 & \textbf{99} & 77 & 80 & 36 & 98 & \textbf{98} & \textbf{99} & 0 \\
\textit{Beat Block Hammer} & 91 & 49 & 87 & 49 & 87 & 48 & 43 & 21 & 93 & 23 & 92 & 28 & \textbf{94} & \textbf{74} & 82 & 0 \\
\textit{Blocks Ranking RGB} & 83 & 62 & 82 & 63 & 78 & 57 & 19 & 5 & 72 & 44 & \textbf{88} & 10 & 68 & \textbf{76} & 81 & 0 \\
\textit{Blocks Ranking Size} & 45 & 35 & 46 & \textbf{36} & 41 & 30 & 7 & 1 & 45 & 21 & \textbf{54} & 8 & 42 & 28 & 52 & 0 \\
\textit{Click Alarmclock} & 94 & 83 & 92 & 82 & 90 & 79 & 63 & 11 & 65 & 50 & \textbf{100} & 70 & 98 & \textbf{96} & 99 & 60 \\
\textit{Click Bell} & 95 & 86 & 92 & \textbf{87} & 91 & 85 & 44 & 3 & 31 & 35 & \textbf{98} & 77 & \textbf{98} & 84 & 95 & 7 \\
\textit{Dump Bin Bigbin} & 89 & 70 & 86 & 71 & 84 & 68 & 83 & 24 & 92 & \textbf{84} & 86 & 57 & 90 & 66 & \textbf{94} & 0 \\
\textit{Grab Roller} & 91 & 85 & 88 & 83 & 86 & 77 & 96 & 80 & 99 & 97 & \textbf{100} & 68 & \textbf{100} & \textbf{100} & \textbf{100} & 2 \\
\textit{Handover Block} & 68 & 32 & 66 & \textbf{33} & 63 & 29 & 45 & 8 & 30 & 12 & \textbf{79} & 25 & 16 & 32 & 66 & 0 \\
\textit{Handover Mic} & 97 & 32 & 95 & 35 & 92 & 35 & 98 & 13 & 98 & 6 & 85 & 13 & \textbf{100} & \textbf{100} & 98 & 0 \\
\textit{Hanging Mug} & 43 & 19 & 43 & 22 & 39 & 16 & 11 & 3 & 17 & 14 & \textbf{70} & 10 & 26 & \textbf{36} & 14 & 0 \\
\textit{Lift Pot} & 92 & 41 & 91 & 42 & 88 & 42 & 84 & 36 & \textbf{98} & 35 & 88 & 9 & 86 & \textbf{86} & 91 & 0 \\
\textit{Move Can Pot} & 85 & 26 & 84 & 25 & 81 & 23 & 58 & 21 & 60 & 10 & 94 & 17 & 86 & \textbf{82} & \textbf{96} & 0 \\
\textit{Move Pillbottle Pad} & 86 & 40 & 83 & 39 & 82 & 37 & 21 & 1 & 46 & 32 & 89 & 22 & 32 & \textbf{58} & \textbf{92} & 0 \\
\textit{Move Playingcard Away} & 93 & 77 & 90 & 76 & 88 & 75 & 53 & 22 & 84 & 65 & 82 & 35 & 58 & \textbf{82} & \textbf{94} & 0 \\
\textit{Move Stapler Pad} & 35 & 32 & 35 & 30 & 30 & 26 & 0 & 2 & 20 & 18 & \textbf{43} & 12 & 26 & \textbf{40} & 33 & 0 \\
\textit{Open Laptop} & 85 & 80 & 81 & 78 & 80 & 75 & 85 & 46 & \textbf{93} & 68 & 85 & 82 & 78 & \textbf{88} & 84 & 0 \\
\textit{Open Microwave} & 64 & 43 & 61 & 42 & 59 & 43 & 80 & 50 & \textbf{86} & \textbf{59} & 68 & 12 & 82 & 50 & 17 & 0 \\
\textit{Pick Diverse Bottles} & \textbf{82} & \textbf{55} & 78 & 54 & 78 & 50 & 27 & 6 & 66 & 42 & 77 & 44 & 38 & 50 & 72 & 0 \\
\textit{Pick Dual Bottles} & 85 & \textbf{68} & 80 & 67 & 81 & 64 & 57 & 12 & 72 & 57 & \textbf{92} & 67 & 26 & 56 & 87 & 1 \\
\textit{Place A2B Left} & \textbf{77} & 47 & 74 & 49 & 73 & 43 & 31 & 1 & 71 & 49 & 71 & 19 & 68 & \textbf{72} & 69 & 0 \\
\textit{Place A2B Right} & 67 & 60 & \textbf{68} & 59 & 62 & 55 & 27 & 6 & \textbf{68} & 39 & 62 & 42 & 58 & \textbf{68} & 60 & 1 \\
\textit{Place Bread Basket} & \textbf{88} & 69 & 85 & 69 & 83 & 68 & 17 & 4 & 63 & 60 & 87 & \textbf{77} & 60 & 68 & 87 & 0 \\
\textit{Place Bread Skillet} & 78 & 50 & 78 & 51 & 73 & 51 & 23 & 1 & 76 & 47 & 82 & \textbf{69} & 80 & 50 & \textbf{85} & 0 \\
\textit{Place Burger Fries} & 95 & 85 & 91 & 83 & 91 & 81 & 80 & 4 & 82 & \textbf{86} & 86 & 72 & 82 & \textbf{86} & \textbf{97} & 0 \\
\textit{Place Can Basket} & 73 & 35 & 72 & 35 & 69 & 33 & 41 & 5 & 56 & 10 & \textbf{83} & \textbf{51} & 20 & 22 & 77 & 0 \\
\textit{Place Cans Plasticbox} & 92 & 56 & 90 & 58 & 87 & 56 & 34 & 2 & 31 & \textbf{73} & 94 & 48 & 8 & 18 & \textbf{98} & 0 \\
\textit{Place Container Plate} & 96 & 86 & 91 & 86 & 92 & 84 & 88 & 45 & 92 & 72 & 93 & 82 & 94 & \textbf{94} & \textbf{100} & 0 \\
\textit{Place Dual Shoes} & 66 & 48 & 66 & 45 & 61 & 44 & 15 & 0 & \textbf{70} & 45 & 66 & 19 & 68 & \textbf{72} & 67 & 0 \\
\textit{Place Empty Cup} & 97 & 78 & 94 & 79 & 92 & 76 & 37 & 11 & 96 & 80 & \textbf{99} & 70 & 90 & \textbf{90} & 90 & 0 \\
\textit{Place Fan} & 74 & 43 & 73 & 43 & 69 & 42 & 20 & 10 & 66 & 26 & 48 & 17 & \textbf{78} & \textbf{74} & 59 & 0 \\
\textit{Place Mouse Pad} & 54 & \textbf{44} & 52 & 43 & 49 & 40 & 7 & 1 & 34 & 31 & 54 & 9 & 26 & \textbf{44} & \textbf{55} & 0 \\
\textit{Place Object Basket} & 78 & 61 & 77 & 61 & 73 & 55 & 16 & 2 & 70 & 29 & 75 & 40 & 74 & \textbf{64} & \textbf{82} & 0 \\
\textit{Place Object Scale} & 71 & 42 & 67 & 41 & 66 & 36 & 10 & 0 & 78 & 38 & 79 & 24 & 64 & \textbf{54} & \textbf{83} & 0 \\
\textit{Place Object Stand} & 86 & 80 & 85 & \textbf{81} & 82 & 78 & 36 & 11 & 85 & 47 & 87 & 42 & 88 & 76 & \textbf{94} & 0 \\
\textit{Place Phone Stand} & \textbf{90} & 38 & 87 & 39 & 85 & 35 & 35 & 7 & 65 & 37 & 84 & 21 & 36 & \textbf{52} & 85 & 0 \\
\textit{Place Shoe} & 85 & 77 & 82 & 77 & 81 & 72 & 28 & 6 & 82 & 50 & 83 & 52 & \textbf{88} & \textbf{92} & 87 & 0 \\
\textit{Press Stapler} & 82 & 70 & 83 & 71 & 78 & 67 & 62 & 29 & 79 & 63 & 76 & 61 & \textbf{90} & \textbf{74} & \textbf{90} & 3 \\
\textit{Put Bottles Dustbin} & 74 & 50 & 69 & 49 & 69 & 46 & 54 & 13 & \textbf{78} & 50 & 68 & 19 & 68 & \textbf{54} & 55 & 0 \\
\textit{Put Object Cabinet} & 53 & 44 & 51 & 42 & 48 & 40 & 68 & 18 & 39 & 22 & 69 & 47 & \textbf{78} & \textbf{82} & 42 & 0 \\
\textit{Rotate QRcode} & 81 & 28 & 81 & 30 & 76 & 28 & 68 & 15 & \textbf{90} & 21 & 79 & \textbf{67} & 54 & 58 & 81 & 0 \\
\textit{Scan Object} & 72 & \textbf{57} & 71 & 56 & 67 & 52 & 18 & 1 & 49 & 40 & \textbf{73} & 53 & 32 & 46 & 68 & 0 \\
\textit{Shake Bottle Horizontally} & 89 & 80 & 85 & 82 & 84 & 80 & 99 & 51 & 99 & \textbf{100} & 98 & 70 & \textbf{100} & 92 & \textbf{100} & 9 \\
\textit{Shake Bottle} & 99 & 81 & 98 & 83 & 97 & 82 & 97 & 60 & \textbf{100} & \textbf{100} & 98 & 72 & \textbf{100} & 98 & \textbf{100} & 10 \\
\textit{Stack Blocks Three} & 80 & 29 & 79 & 30 & 76 & 28 & 17 & 0 & 77 & 25 & \textbf{95} & \textbf{82} & 60 & 78 & 89 & 0 \\
\textit{Stack Blocks Two} & 96 & 78 & 93 & 78 & 91 & 79 & 42 & 1 & 91 & 43 & \textbf{100} & 34 & 80 & \textbf{92} & 99 & 0 \\
\textit{Stack Bowls Three} & \textbf{82} & 61 & 79 & 62 & 78 & 59 & 66 & 24 & 81 & 52 & \textbf{82} & 27 & 70 & \textbf{64} & 80 & 0 \\
\textit{Stack Bowls Two} & 92 & 71 & 88 & 76 & 88 & 73 & 91 & 41 & \textbf{94} & 70 & \textbf{94} & \textbf{81} & 90 & 74 & \textbf{94} & 0 \\
\textit{Stamp Seal} & 73 & 36 & 71 & 34 & 69 & 31 & 3 & 4 & 53 & 21 & \textbf{74} & 10 & 52 & \textbf{54} & 30 & 0 \\
\textit{Turn Switch} & 65 & 52 & 62 & \textbf{53} & 61 & 50 & 27 & 23 & 52 & 25 & \textbf{86} & 11 & 42 & 52 & 39 & 3 \\
\midrule
\textbf{Average} & 80.06 & 56.34 & 77.90 & 56.56 & 75.56 & 53.84 & 46.42 & 16.34 & 70.66 & 46.00 & \textbf{81.50} & 41.80 & 66.80 & \textbf{67.92} & 77.76 & 1.92 \\
\bottomrule[0.5mm]
\end{tabular}%
}
\end{table*}

\subsection{DexJoCo}
\label{sec:dexjoco-per-task}

Table~\ref{tab:dexjoco-per-task} reports the per-task success rates for the multi-task \texttt{rand-obj} evaluation on DexJoCo.
The DP-T and $\pi_{0.5}$ entries are transcribed from the multi-task columns of Table~IV in the DexJoCo paper~\cite{wang2026dexjoco}.
WLA-0 and \method\ use the same task order and evaluation protocol as in Sec.~\ref{sec:dexjoco}.

\begin{table*}[t]
\centering
\caption{\textbf{Per-task success rates (\%) on the multi-task \texttt{rand-obj} setting of DexJoCo.} Each entry is the mean $\pm$ standard deviation across three evaluation seeds, with 50 episodes per task and seed.
% The DP-T and $\pi_{0.5}$ results are from the multi-task columns of DexJoCo Table~IV~\cite{wang2026dexjoco}.
``/B'' denotes a bimanual task.
}
\label{tab:dexjoco-per-task}
\small
\setlength{\tabcolsep}{6pt}
\begin{tabular}{lccccc}
\toprule
Task & DP-T & $\pi_{0.5}$ & WLA-0 & Always On & \method \\
\midrule
Hammer Nail       & $58.7 \pm 5.0$  & $74.7 \pm 2.3$  & $78.0 \pm 6.0$  & $60.0 \pm 3.5$  & $57.3 \pm 4.2$ \\
Click Mouse       & $38.7 \pm 3.1$  & $48.0 \pm 6.9$  & $56.0 \pm 5.3$  & $65.3 \pm 9.0$  & $64.0 \pm 11.1$ \\
Pick Bucket       & $55.3 \pm 7.6$  & $60.7 \pm 2.3$  & $80.7 \pm 4.2$  & $84.0 \pm 4.0$  & $83.3 \pm 4.6$ \\
Pinch Tongs       & $6.0 \pm 5.3$   & $44.0 \pm 15.9$ & $26.0 \pm 5.3$  & $45.3 \pm 11.5$ & $44.7 \pm 13.3$ \\
Fold Glasses      & $11.3 \pm 5.0$  & $28.0 \pm 4.0$  & $47.3 \pm 3.1$  & $46.0 \pm 2.0$  & $44.7 \pm 2.3$ \\
Water Plant       & $60.0 \pm 6.9$  & $79.3 \pm 9.5$  & $26.0 \pm 5.3$  & $72.7 \pm 3.1$  & $76.0 \pm 4.0$ \\
Unlock iPad /B    & $0.0 \pm 0.0$   & $0.0 \pm 0.0$   & $2.0 \pm 2.0$   & $4.0 \pm 2.0$   & $4.7 \pm 2.3$ \\
Hanoi /B          & $8.0 \pm 2.0$   & $4.7 \pm 3.1$   & $30.7 \pm 11.7$ & $17.3 \pm 1.2$  & $15.3 \pm 1.2$ \\
Assembly /B       & $1.3 \pm 2.3$   & $4.0 \pm 5.3$   & $0.0 \pm 0.0$   & $3.3 \pm 1.2$   & $2.0 \pm 2.0$ \\
Microwave /B      & $42.7 \pm 6.4$  & $34.7 \pm 13.6$ & $80.0 \pm 8.0$  & $62.7 \pm 9.9$  & $61.3 \pm 11.4$ \\
Photograph /B     & $28.0 \pm 6.0$  & $7.3 \pm 5.0$   & $3.3 \pm 2.3$   & $15.3 \pm 1.2$  & $17.3 \pm 2.3$ \\
\midrule
\textbf{Average}  & $28.2 \pm 2.2$ & $35.0 \pm 2.8$ & $39.1 \pm 1.9$ & $43.3 \pm 1.4$ & $42.8 \pm 1.5$ \\
\bottomrule
\end{tabular}
\end{table*}

% \subsection{DexHoldem Real-Robot Rollouts}
% \label{sec:dexholdem-rollouts}

% Figure~\ref{fig:dexholdem-rollouts} illustrates \method's chip-pushing and card-pickup behavior in the real-world DexHoldem setting.
% Figure~\ref{fig:dexholdem-rollouts} in Appendix~\ref{sec:dexholdem-rollouts} shows qualitative real-robot rollouts.

%% file: main.bib
@misc{yang2026wla,
  author = {Yi Yang and Zhihong Liu and Siqi Kou and Yiyang Chen and Yanzhe Hu and Jianbo Zhou and Boyuan Zhao and Zhijie Wei and Xiao Xia and Xueqi Li and Pengfei Liu and Zhijie Deng},
  title = {World-Language-Action Model for Unified World Modeling, Language Reasoning, and Action Synthesis},
  year = {2026},
  eprint = {2606.05979},
  doi = {10.48550/arXiv.2606.05979},
  note = {arXiv:2606.05979v1},
  archivePrefix = {arXiv},
  url = {https://arxiv.org/abs/2606.05979v1}
}

@misc{lin2025da3,
  author = {Haotong Lin and Sili Chen and Junhao Liew and Donny Y. Chen and Zhenyu Li and Guang Shi and Jiashi Feng and Bingyi Kang},
  title = {{Depth Anything 3}: Recovering the Visual Space from Any Views},
  year = {2025},
  eprint = {2511.10647},
  doi = {10.48550/arXiv.2511.10647},
  note = {arXiv:2511.10647v1},
  archivePrefix = {arXiv},
  url = {https://arxiv.org/abs/2511.10647v1}
}

@inproceedings{wang2024searaft,
  author = {Yihan Wang and Lahav Lipson and Jia Deng},
  title = {{SEA-RAFT}: Simple, Efficient, Accurate {RAFT} for Optical Flow},
  booktitle = {European Conference on Computer Vision (ECCV)},
  year = {2024},
  eprint = {2405.14793},
  doi = {10.48550/arXiv.2405.14793},
  archivePrefix = {arXiv},
  url = {https://arxiv.org/abs/2405.14793v1}
}

@inproceedings{xie2024sana,
  author = {Enze Xie and Junsong Chen and Junyu Chen and Han Cai and Haotian Tang and Yujun Lin and Zhekai Zhang and Muyang Li and Ligeng Zhu and Yao Lu and Song Han},
  title = {{SANA}: Efficient High-Resolution Text-to-Image Synthesis with Linear Diffusion Transformers},
  booktitle = {International Conference on Learning Representations (ICLR)},
  year = {2025},
  eprint = {2410.10629},
  doi = {10.48550/arXiv.2410.10629},
  note = {Oral presentation},
  archivePrefix = {arXiv},
  url = {https://arxiv.org/abs/2410.10629v3}
}

@inproceedings{lipman2023flow,
  author = {Yaron Lipman and Ricky T. Q. Chen and Heli Ben-Hamu and Maximilian Nickel and Matthew Le},
  title = {Flow Matching for Generative Modeling},
  booktitle = {International Conference on Learning Representations},
  year = {2023},
  eprint = {2210.02747},
  archivePrefix = {arXiv},
  doi = {10.48550/arXiv.2210.02747},
  url = {https://openreview.net/forum?id=PqvMRDCJT9t}
}

@misc{chen2025robotwin,
  author = {Tianxing Chen and Zanxin Chen and Baijun Chen and Zijian Cai and Yibin Liu and Zixuan Li and Qiwei Liang and Xianliang Lin and Yiheng Ge and Zhenyu Gu and Weiliang Deng and Yubin Guo and Tian Nian and Xuanbing Xie and Qiangyu Chen and Kailun Su and Tianling Xu and Guodong Liu and Mengkang Hu and Gao, {Huan-ang} and Kaixuan Wang and Zhixuan Liang and Yusen Qin and Xiaokang Yang and Ping Luo and Yao Mu},
  title = {{RoboTwin 2.0}: A Scalable Data Generator and Benchmark with Strong Domain Randomization for Robust Bimanual Robotic Manipulation},
  year = {2025},
  eprint = {2506.18088},
  doi = {10.48550/arXiv.2506.18088},
  note = {arXiv:2506.18088v2},
  archivePrefix = {arXiv},
  url = {https://arxiv.org/abs/2506.18088v2}
}

@misc{wang2026dexjoco,
  author = {Hanwen Wang and Weizhi Zhao and Xiangyu Wang and Siyuan Huang and He Lin and Boyuan Zheng and Rongtao Xu and Gang Wang and Yao Mu and He Wang and Lue Fan and Hongsheng Li and Zhaoxiang Zhang and Tieniu Tan},
  title = {{DexJoCo}: A Benchmark and Toolkit for Task-Oriented Dexterous Manipulation on {MuJoCo}},
  year = {2026},
  eprint = {2605.16257},
  doi = {10.48550/arXiv.2605.16257},
  note = {arXiv:2605.16257v2},
  archivePrefix = {arXiv},
  url = {https://arxiv.org/abs/2605.16257v2}
}

@misc{chen2026dexholdem,
  author = {Feng Chen and Tianzhe Chu and Li Sun and Pei Zhou and Zhuxiu Xu and Shenghua Gao and Yuexiang Zhai and Yanchao Yang and Yi Ma},
  title = {{DexHoldem}: An Agentic Robotics Benchmark for Dexterous Manipulation in {Texas Hold'em}},
  year = {2026},
  eprint = {2605.18727},
  doi = {10.48550/arXiv.2605.18727},
  note = {arXiv:2605.18727v3},
  archivePrefix = {arXiv},
  url = {https://arxiv.org/abs/2605.18727v3}
}

@misc{yuan2026fastwam,
  author = {Tianyuan Yuan and Zibin Dong and Yicheng Liu and Hang Zhao},
  title = {{Fast-WAM}: Do World Action Models Need Test-time Future Imagination?},
  year = {2026},
  eprint = {2603.16666},
  doi = {10.48550/arXiv.2603.16666},
  note = {arXiv:2603.16666v2},
  archivePrefix = {arXiv},
  url = {https://arxiv.org/abs/2603.16666v2}
}

@misc{zhang2026imagewam,
  author = {Yuyang Zhang and Wenyao Zhang and Zekun Qi and He Zhang and Haitao Lin and Jingbo Zhang and Yao Mu and Xiaokang Yang and Wenjun Zeng and Xin Jin},
  title = {{ImageWAM}: Do World Action Models Really Need Video Generation, or Just Image Editing?},
  year = {2026},
  eprint = {2606.19531},
  doi = {10.48550/arXiv.2606.19531},
  note = {arXiv:2606.19531v1},
  archivePrefix = {arXiv},
  url = {https://arxiv.org/abs/2606.19531v1}
}

@misc{gigabrain2026,
  author = {{GigaBrain Team} and Angen Ye and Axiang Sun and Can Jin and Chenxi Cheng and Dengke Shang and Dingqian Zhang and Guan Huang and Guangqiang Wang and Guangqing Ding and Guo Li and Hangcong Li and Hongtao Lu and Jianbo Qin and Jiming Mao and Jing Zhu and Jindi Lv and Jingzhi Cui and Junjie Xie and Junyi Bao and Kai Liu and Lei Yuan and Limin Long and Lv Feng and Mingming Yu and Peng Li and Pengfei Yi and Qi Li and Qianli Zhang and Qingfang Li and Qitang Hu and Rui Zhang and Shaoyan Sun and Shibo Sun and Shiying Duan and Tenghui Chen and Tianze Liu and Weijie Ke and Wenyao Xue and Xiaofeng Wang and Xiaoyu Tian and Xinyu Liu and Xinze Chen and Yang Wang and Yankai Wang and Yejun Zeng and Yifei Nie and Yilong Li and Yilong Liu and Yongchao Feng and Yumeng Wang and Yun Ye and Zhichao Liu and Ziheng He and Zonghai Yang and Zheng Zhu},
  title = {GigaBrain-0.7: Scaling Embodied Foundation Models to Emergent Capabilities with a Three-System Architecture},
  year = {2026},
  eprint = {2608.15875},
  archivePrefix = {arXiv},
  doi = {10.48550/arXiv.2608.15875},
  url = {https://arxiv.org/abs/2608.15875}
}

@misc{yang20264dwam,
  author = {Lishan Yang and Wenxuan Song and Xi Wang and Pingyue Sheng and Zheng Fang and Ziyang Zhou and Junjie He and Haodong Yan and Jiayi Chen and Nan Sun and Qiao Sun and Pengwei Wang and Lingqiao Liu and Yan Wang and Yuxiang Gao and Feras Dayoub and Haoang Li},
  title = {4D-WAM: Infusing Spatiotemporal Awareness into World Action Models through Trajectory Fields},
  year = {2026},
  eprint = {2608.08023},
  archivePrefix = {arXiv},
  doi = {10.48550/arXiv.2608.08023},
  url = {https://arxiv.org/abs/2608.08023}
}

@misc{bharadhwaj2024track2act,
  author = {Homanga Bharadhwaj and Roozbeh Mottaghi and Abhinav Gupta and Shubham Tulsiani},
  title = {{Track2Act}: Predicting Point Tracks from Internet Videos enables Generalizable Robot Manipulation},
  year = {2024},
  eprint = {2405.01527},
  doi = {10.48550/arXiv.2405.01527},
  note = {arXiv:2405.01527v2},
  archivePrefix = {arXiv},
  url = {https://arxiv.org/abs/2405.01527v2}
}

@misc{yue2024deervla,
  author = {Yang Yue and Yulin Wang and Bingyi Kang and Yizeng Han and Shenzhi Wang and Shiji Song and Jiashi Feng and Gao Huang},
  title = {{DeeR-VLA}: Dynamic Inference of Multimodal Large Language Models for Efficient Robot Execution},
  year = {2024},
  eprint = {2411.02359},
  doi = {10.48550/arXiv.2411.02359},
  note = {arXiv:2411.02359v1},
  archivePrefix = {arXiv},
  url = {https://arxiv.org/abs/2411.02359v1}
}

@misc{dang2026rynnbrain,
  author = {Ronghao Dang and Jiayan Guo and Bohan Hou and Sicong Leng and Kehan Li and Xin Li and Jiangpin Liu and Yunxuan Mao and Zhikai Wang and Yuqian Yuan and Minghao Zhu and Xiao Lin and Yang Bai and Qian Jiang and Yaxi Zhao and Minghua Zeng and Junlong Gao and Yuming Jiang and Jun Cen and Siteng Huang and Liuyi Wang and Wenqiao Zhang and Chengju Liu and Jianfei Yang and Shijian Lu and Deli Zhao},
  title = {{RynnBrain}: Open Embodied Foundation Models},
  year = {2026},
  eprint = {2602.14979},
  doi = {10.48550/arXiv.2602.14979},
  note = {arXiv:2602.14979v1},
  archivePrefix = {arXiv},
  url = {https://arxiv.org/abs/2602.14979v1}
}

@misc{pan2025metaqueries,
  author = {Xichen Pan and Satya Narayan Shukla and Aashu Singh and Zhuokai Zhao and Shlok Kumar Mishra and Jialiang Wang and Zhiyang Xu and Jiuhai Chen and Kunpeng Li and Felix Juefei-Xu and Ji Hou and Saining Xie},
  title = {Transfer between Modalities with {MetaQueries}},
  year = {2025},
  eprint = {2504.06256},
  note = {arXiv:2504.06256v1},
  archivePrefix = {arXiv},
  doi = {10.48550/arXiv.2504.06256},
  url = {https://arxiv.org/abs/2504.06256v1}
}

@inproceedings{zhao2023act,
  author = {Tony Z. Zhao and Vikash Kumar and Sergey Levine and Chelsea Finn},
  title = {Learning Fine-Grained Bimanual Manipulation with Low-Cost Hardware},
  booktitle = {Proceedings of Robotics: Science and Systems},
  year = {2023},
  doi = {10.15607/RSS.2023.XIX.016},
  url = {https://www.roboticsproceedings.org/rss19/p016.html}
}

@inproceedings{black2025pi0,
  author = {Kevin Black and Noah Brown and Danny Driess and Adnan Esmail and Michael Robert Equi and Chelsea Finn and Niccolo Fusai and Lachy Groom and Karol Hausman and Brian Ichter and Szymon Jakubczak and Tim Jones and Liyiming Ke and Sergey Levine and Adrian Li-Bell and Mohith Mothukuri and Suraj Nair and Karl Pertsch and Lucy Xiaoyang Shi and Laura Smith and James Tanner and Quan Vuong and Anna Walling and Haohuan Wang and Ury Zhilinsky},
  title = {{$\pi_0$}: A Vision-Language-Action Flow Model for General Robot Control},
  booktitle = {Proceedings of Robotics: Science and Systems},
  year = {2025},
  doi = {10.15607/RSS.2025.XXI.010},
  url = {https://www.roboticsproceedings.org/rss21/p010.html}
}

@inproceedings{peebles2023dit,
  author = {William Peebles and Saining Xie},
  title = {Scalable Diffusion Models with Transformers},
  booktitle = {IEEE/CVF International Conference on Computer Vision (ICCV)},
  year = {2023},
  pages = {4172--4182},
  doi = {10.1109/ICCV51070.2023.00387},
  url = {https://openaccess.thecvf.com/content/ICCV2023/html/Peebles_Scalable_Diffusion_Models_with_Transformers_ICCV_2023_paper.html}
}

@inproceedings{rombach2022ldm,
  author = {Robin Rombach and Andreas Blattmann and Dominik Lorenz and Patrick Esser and Bj{\"o}rn Ommer},
  title = {High-Resolution Image Synthesis with Latent Diffusion Models},
  booktitle = {IEEE/CVF Conference on Computer Vision and Pattern Recognition (CVPR)},
  year = {2022},
  pages = {10674--10685},
  doi = {10.1109/CVPR52688.2022.01042},
  url = {https://openaccess.thecvf.com/content/CVPR2022/html/Rombach_High-Resolution_Image_Synthesis_With_Latent_Diffusion_Models_CVPR_2022_paper.html}
}

@inproceedings{chen2024dcae,
  author = {Junyu Chen and Han Cai and Junsong Chen and Enze Xie and Shang Yang and Haotian Tang and Muyang Li and Yao Lu and Song Han},
  title = {Deep Compression Autoencoder for Efficient High-Resolution Diffusion Models},
  booktitle = {International Conference on Learning Representations (ICLR)},
  year = {2025},
  eprint = {2410.10733},
  archivePrefix = {arXiv},
  doi = {10.48550/arXiv.2410.10733},
  url = {https://arxiv.org/abs/2410.10733v8}
}

@inproceedings{vaswani2017attention,
  author = {Ashish Vaswani and Noam Shazeer and Niki Parmar and Jakob Uszkoreit and Llion Jones and Aidan N. Gomez and {\L{}ukasz} Kaiser and Illia Polosukhin},
  title = {Attention Is All You Need},
  booktitle = {Advances in Neural Information Processing Systems},
  volume = {30},
  year = {2017},
  doi = {10.48550/arXiv.1706.03762},
  url = {https://proceedings.neurips.cc/paper_files/paper/2017/hash/3f5ee243547dee91fbd053c1c4a845aa-Abstract.html}
}

@misc{intelligence2025pi05,
  author = {{Physical Intelligence} and Black, Kevin and Brown, Noah and Darpinian, James and Dhabalia, Karan and Driess, Danny and Esmail, Adnan and Equi, Michael and Finn, Chelsea and Fusai, Niccolo and Galliker, Manuel Y. and Ghosh, Dibya and Groom, Lachy and Hausman, Karol and Ichter, Brian and Jakubczak, Szymon and Jones, Tim and Ke, Liyiming and LeBlanc, Devin and Levine, Sergey and Li-Bell, Adrian and Mothukuri, Mohith and Nair, Suraj and Pertsch, Karl and Ren, Allen Z. and Shi, Lucy Xiaoyang and Smith, Laura and Springenberg, Jost Tobias and Stachowicz, Kyle and Tanner, James and Vuong, Quan and Walke, Homer and Walling, Anna and Wang, Haohuan and Yu, Lili and Zhilinsky, Ury},
  title = {{$\pi_{0.5}$}: A Vision-Language-Action Model with Open-World Generalization},
  year = {2025},
  eprint = {2504.16054},
  note = {arXiv:2504.16054v1},
  archivePrefix = {arXiv},
  doi = {10.48550/arXiv.2504.16054},
  url = {https://arxiv.org/abs/2504.16054v1}
}

@misc{kim2025openvlaoft,
  author = {Kim, Moo Jin and Finn, Chelsea and Liang, Percy},
  title = {Fine-Tuning Vision-Language-Action Models: Optimizing Speed and Success},
  year = {2025},
  eprint = {2502.19645},
  note = {arXiv:2502.19645v1},
  archivePrefix = {arXiv},
  doi = {10.48550/arXiv.2502.19645},
  url = {https://arxiv.org/abs/2502.19645v1}
}

@misc{ye2026dreamzero,
  author = {Ye, Seonghyeon and Ge, Yunhao and Zheng, Kaiyuan and Gao, Shenyuan and Yu, Sihyun and Kurian, George and Indupuru, Suneel and Tan, You Liang and Zhu, Chuning and Xiang, Jiannan and Malik, Ayaan and Lee, Kyungmin and Liang, William and Ranawaka, Nadun and Gu, Jiasheng and Xu, Yinzhen and Wang, Guanzhi and Hu, Fengyuan and Narayan, Avnish and Bjorck, Johan and Wang, Jing and Kim, Gwanghyun and Niu, Dantong and Zheng, Ruijie and Xie, Yuqi and Wu, Jimmy and Wang, Qi and Julian, Ryan and Xu, Danfei and Du, Yilun and Chebotar, Yevgen and Reed, Scott and Kautz, Jan and Zhu, Yuke and Fan, Linxi "Jim" and Jang, Joel},
  title = {World Action Models are Zero-shot Policies},
  year = {2026},
  eprint = {2602.15922},
  note = {arXiv:2602.15922v1},
  archivePrefix = {arXiv},
  doi = {10.48550/arXiv.2602.15922},
  url = {https://arxiv.org/abs/2602.15922v1}
}

@misc{kim2026cosmospolicy,
  author = {Kim, Moo Jin and Gao, Yihuai and Lin, Tsung-Yi and Lin, Yen-Chen and Ge, Yunhao and Lam, Grace and Liang, Percy and Song, Shuran and Liu, Ming-Yu and Finn, Chelsea and Gu, Jinwei},
  title = {Cosmos Policy: Fine-Tuning Video Models for Visuomotor Control and Planning},
  year = {2026},
  eprint = {2601.16163},
  note = {arXiv:2601.16163v1},
  archivePrefix = {arXiv},
  doi = {10.48550/arXiv.2601.16163},
  url = {https://arxiv.org/abs/2601.16163v1}
}

@inproceedings{kim2024openvla,
  author = {Kim, Moo Jin and Pertsch, Karl and Karamcheti, Siddharth and Xiao, Ted and Balakrishna, Ashwin and Nair, Suraj and Rafailov, Rafael and Foster, Ethan and Lam, Grace and Sanketi, Pannag and Vuong, Quan and Kollar, Thomas and Burchfiel, Benjamin and Tedrake, Russ and Sadigh, Dorsa and Levine, Sergey and Liang, Percy and Finn, Chelsea},
  title = {{OpenVLA}: An Open-Source Vision-Language-Action Model},
  booktitle = {Conference on Robot Learning (CoRL)},
  year = {2024},
  eprint = {2406.09246},
  archivePrefix = {arXiv},
  doi = {10.48550/arXiv.2406.09246},
  url = {https://openreview.net/forum?id=ZMnD6QZAE6}
}

@inproceedings{hu2025vpp,
  author = {Hu, Yucheng and Guo, Yanjiang and Wang, Pengchao and Chen, Xiaoyu and Wang, Yen-Jen and Zhang, Jianke and Sreenath, Koushil and Lu, Chaochao and Chen, Jianyu},
  title = {Video Prediction Policy: A Generalist Robot Policy with Predictive Visual Representations},
  booktitle = {Proceedings of the 42nd International Conference on Machine Learning},
  pages = {24328--24346},
  series = {Proceedings of Machine Learning Research},
  volume = {267},
  year = {2025},
  eprint = {2412.14803},
  note = {Spotlight paper},
  archivePrefix = {arXiv},
  doi = {10.48550/arXiv.2412.14803},
  url = {https://proceedings.mlr.press/v267/hu25g.html}
}

@misc{collins2026flomo,
  author = {Collins, Jeremy and Patel, Namra and Agarwal, Ayush and Govil, Shitij and Garg, Animesh},
  title = {{FloMo}: {3D} Scene Flow as a World Action Model Intermediate for Learning from Human Video},
  year = {2026},
  eprint = {2611.05062},
  note = {arXiv:2611.05062v2},
  archivePrefix = {arXiv},
  doi = {10.48550/arXiv.2611.05062},
  url = {https://arxiv.org/abs/2611.05062v2}
}

@inproceedings{zhu2025uwm,
  author = {Zhu, Chuning and Yu, Raymond and Feng, Siyuan and Burchfiel, Benjamin and Shah, Paarth and Gupta, Abhishek},
  title = {Unified World Models: Coupling Video and Action Diffusion for Pretraining on Large Robotic Datasets},
  booktitle = {Proceedings of Robotics: Science and Systems},
  year = {2025},
  eprint = {2504.02792},
  archivePrefix = {arXiv},
  doi = {10.15607/RSS.2025.XXI.015},
  url = {https://www.roboticsproceedings.org/rss21/p015.html}
}

@inproceedings{zheng2025flare,
  author = {Zheng, Ruijie and Wang, Jing and Reed, Scott and Bjorck, Johan and Fang, Yu and Hu, Fengyuan and Jang, Joel and Kundalia, Kaushil and Lin, Zongyu and Magne, Loic and Narayan, Avnish and Tan, You Liang and Wang, Guanzhi and Wang, Qi and Xiang, Jiannan and Xu, Yinzhen and Ye, Seonghyeon and Kautz, Jan and Huang, Furong and Zhu, Yuke and Fan, Linxi},
  title = {{FLARE}: Robot Learning with Implicit World Modeling},
  booktitle = {Conference on Robot Learning (CoRL)},
  year = {2025},
  eprint = {2505.15659},
  archivePrefix = {arXiv},
  doi = {10.48550/arXiv.2505.15659},
  url = {https://ut-austin-rpl.github.io/publications/2025/09/30/zheng-corl25-flare/}
}

@inproceedings{brohan2022rt1,
  author = {Brohan, Anthony and Brown, Noah and Carbajal, Justice and Chebotar, Yevgen and Dabis, Joseph and Finn, Chelsea and Gopalakrishnan, Keerthana and Hausman, Karol and Herzog, Alexander and Hsu, Jasmine and Ibarz, Julian and Ichter, Brian and Irpan, Alex and Jackson, Tomas and Jesmonth, Sally and Joshi, Nikhil and Julian, Ryan and Kalashnikov, Dmitry and Kuang, Yuheng and Leal, Isabel and Lee, Kuang-Huei and Levine, Sergey and Lu, Yao and Malla, Utsav and Manjunath, Deeksha and Mordatch, Igor and Nachum, Ofir and Parada, Carolina and Peralta, Jodilyn and Perez, Emily and Pertsch, Karl and Quiambao, Jornell and Rao, Kanishka and Ryoo, Michael S. and Salazar, Grecia and Sanketi, Pannag R. and Sayed, Kevin and Singh, Jaspiar and Sontakke, Sumedh and Stone, Austin and Tan, Clayton and Tran, Huong and Vanhoucke, Vincent and Vega, Steve and Vuong, Quan H. and Xia, Fei and Xiao, Ted and Xu, Peng and Xu, Sichun and Yu, Tianhe and Zitkovich, Brianna},
  title = {{RT-1}: Robotics Transformer for Real-World Control at Scale},
  booktitle = {Proceedings of Robotics: Science and Systems},
  year = {2023},
  eprint = {2212.06817},
  archivePrefix = {arXiv},
  doi = {10.15607/RSS.2023.XIX.025},
  url = {https://www.roboticsproceedings.org/rss19/p025.html}
}

@inproceedings{driess2023palme,
  author = {Driess, Danny and Xia, Fei and Sajjadi, Mehdi S. M. and Lynch, Corey and Chowdhery, Aakanksha and Ichter, Brian and Wahid, Ayzaan and Tompson, Jonathan and Vuong, Quan and Yu, Tianhe and Huang, Wenlong and Chebotar, Yevgen and Sermanet, Pierre and Duckworth, Daniel and Levine, Sergey and Vanhoucke, Vincent and Hausman, Karol and Toussaint, Marc and Greff, Klaus and Zeng, Andy and Mordatch, Igor and Florence, Pete},
  title = {{PaLM-E}: An Embodied Multimodal Language Model},
  booktitle = {Proceedings of the 40th International Conference on Machine Learning},
  pages = {8469--8488},
  series = {Proceedings of Machine Learning Research},
  volume = {202},
  year = {2023},
  eprint = {2303.03378},
  archivePrefix = {arXiv},
  doi = {10.48550/arXiv.2303.03378},
  url = {https://proceedings.mlr.press/v202/driess23a.html}
}

@misc{brohan2023rt2,
  author = {Brohan, Anthony and Brown, Noah and Carbajal, Justice and Chebotar, Yevgen and Chen, Xi and Choromanski, Krzysztof and Ding, Tianli and Driess, Danny and Dubey, Avinava and Finn, Chelsea and others},
  title = {{RT-2}: Vision-Language-Action Models Transfer Web Knowledge to Robotic Control},
  year = {2023},
  eprint = {2307.15818},
  note = {arXiv:2307.15818v1},
  archivePrefix = {arXiv},
  doi = {10.48550/arXiv.2307.15818},
  url = {https://arxiv.org/abs/2307.15818v1}
}

@inproceedings{openx2023rtx,
  author = {{Open X-Embodiment Collaboration} and O'Neill, Abby and Rehman, Abdul and Gupta, Abhinav and Maddukuri, Abhiram and Gupta, Abhishek and Padalkar, Abhishek and Lee, Abraham and Pooley, Acorn and Gupta, Agrim and others},
  title = {Open {X}-Embodiment: Robotic Learning Datasets and {RT-X} Models},
  booktitle = {IEEE International Conference on Robotics and Automation (ICRA)},
  year = {2024},
  eprint = {2310.08864},
  archivePrefix = {arXiv},
  doi = {10.1109/ICRA57147.2024.10611477},
  url = {https://ieeexplore.ieee.org/document/10611477}
}

@inproceedings{octo2024,
  author = {{Octo Model Team} and Ghosh, Dibya and Walke, Homer and Pertsch, Karl and Black, Kevin and Mees, Oier and Dasari, Sudeep and Hejna, Joey and Kreiman, Tobias and Xu, Charles and others},
  title = {{Octo}: An Open-Source Generalist Robot Policy},
  booktitle = {Proceedings of Robotics: Science and Systems},
  year = {2024},
  eprint = {2405.12213},
  archivePrefix = {arXiv},
  doi = {10.48550/arXiv.2405.12213},
  url = {https://roboticsconference.org/2024/program/papers/90/}
}

@inproceedings{chi2023diffusionpolicy,
  author = {Chi, Cheng and Feng, Siyuan and Du, Yilun and Xu, Zhenjia and Cousineau, Eric and Burchfiel, Benjamin C. M. and Song, Shuran},
  title = {Diffusion Policy: Visuomotor Policy Learning via Action Diffusion},
  booktitle = {Proceedings of Robotics: Science and Systems},
  year = {2023},
  eprint = {2303.04137},
  archivePrefix = {arXiv},
  doi = {10.15607/RSS.2023.XIX.026},
  url = {https://www.roboticsproceedings.org/rss19/p026.html}
}

@inproceedings{hou2025dita,
  author = {Hou, Zhi and Zhang, Tianyi and Xiong, Yuwen and Duan, Haonan and Pu, Hengjun and Tong, Ronglei and Zhao, Chengyang and Zhu, Xizhou and Qiao, Yu and Dai, Jifeng and Chen, Yuntao},
  title = {{Dita}: Scaling Diffusion Transformer for Generalist Vision-Language-Action Policy},
  booktitle = {IEEE/CVF International Conference on Computer Vision (ICCV)},
  pages = {7686--7697},
  year = {2025},
  eprint = {2503.19757},
  archivePrefix = {arXiv},
  doi = {10.48550/arXiv.2503.19757},
  url = {https://openaccess.thecvf.com/content/ICCV2025/html/Hou_Dita_Scaling_Diffusion_Transformer_for_Generalist_Vision-Language-Action_Policy_ICCV_2025_paper.html}
}

@misc{bu2025univla,
  author = {Bu, Qingwen and Yang, Yanting and Cai, Jisong and Gao, Shenyuan and Ren, Guanghui and Yao, Maoqing and Luo, Ping and Li, Hongyang},
  title = {{UniVLA}: Learning to Act Anywhere with Task-centric Latent Actions},
  year = {2025},
  eprint = {2505.06111},
  note = {arXiv:2505.06111v3; RSS 2025},
  archivePrefix = {arXiv},
  doi = {10.48550/arXiv.2505.06111},
  url = {https://arxiv.org/abs/2505.06111v3}
}

@inproceedings{li2025cogvla,
  author = {Li, Wei and Zhang, Renshan and Shao, Rui and He, Jie and Nie, Liqiang},
  title = {{CogVLA}: Cognition-Aligned Vision-Language-Action Models via Instruction-Driven Routing and Sparsification},
  booktitle = {Advances in Neural Information Processing Systems},
  volume = {38},
  year = {2025},
  eprint = {2508.21046},
  archivePrefix = {arXiv},
  doi = {10.48550/arXiv.2508.21046},
  url = {https://proceedings.neurips.cc/paper_files/paper/2025/hash/c9028f7874df04843e7bf435ee4cd3c3-Abstract-Conference.html}
}

@misc{nvidia2025grootn1,
  author = {{NVIDIA} and Bjorck, Johan and Castaneda, Fernando and Cherniadev, Nikita and Da, Xingye and Ding, Runyu and Fan, Linxi and Fang, Yu and Fox, Dieter and Hu, Fengyuan and others},
  title = {{GR00T N1}: An Open Foundation Model for Generalist Humanoid Robots},
  year = {2025},
  eprint = {2503.14734},
  note = {arXiv:2503.14734v2},
  archivePrefix = {arXiv},
  doi = {10.48550/arXiv.2503.14734},
  url = {https://arxiv.org/abs/2503.14734v2}
}

@misc{ha2018worldmodels,
  author = {Ha, David and Schmidhuber, J{\"u}rgen},
  title = {World Models},
  year = {2018},
  eprint = {1803.10122},
  note = {arXiv:1803.10122v4},
  archivePrefix = {arXiv},
  doi = {10.48550/arXiv.1803.10122},
  url = {https://arxiv.org/abs/1803.10122v4}
}

@inproceedings{zhao2025cotvla,
  author = {Zhao, Qingqing and Lu, Yao and Kim, Moo Jin and Fu, Zipeng and Zhang, Zhuoyang and Wu, Yecheng and Li, Zhaoshuo and Ma, Qianli and Han, Song and Finn, Chelsea and others},
  title = {{CoT-VLA}: Visual Chain-of-Thought Reasoning for Vision-Language-Action Models},
  booktitle = {IEEE/CVF Conference on Computer Vision and Pattern Recognition (CVPR)},
  pages = {1702--1713},
  year = {2025},
  eprint = {2503.22020},
  archivePrefix = {arXiv},
  doi = {10.48550/arXiv.2503.22020},
  url = {https://openaccess.thecvf.com/content/CVPR2025/html/Zhao_CoT-VLA_Visual_Chain-of-Thought_Reasoning_for_Vision-Language-Action_Models_CVPR_2025_paper.html}
}

@inproceedings{zhang2025dreamvla,
  author = {Zhang, Wenyao and Liu, Hongsi and Qi, Zekun and Wang, Yunnan and Yu, Xinqiang and Zhang, Jiazhao and Dong, Runpei and He, Jiawei and Lu, Fan and Wang, He and others},
  title = {{DreamVLA}: A Vision-Language-Action Model Dreamed with Comprehensive World Knowledge},
  booktitle = {Advances in Neural Information Processing Systems},
  volume = {38},
  year = {2025},
  eprint = {2507.04447},
  archivePrefix = {arXiv},
  doi = {10.48550/arXiv.2507.04447},
  url = {https://proceedings.neurips.cc/paper_files/paper/2025/hash/22d4f952efa13970f0b1ffb22170d416-Abstract-Conference.html}
}

@misc{feng2025vidar,
  author = {Feng, Yao and Tan, Hengkai and Mao, Xinyi and Xiang, Chendong and Liu, Guodong and Huang, Shuhe and Su, Hang and Zhu, Jun},
  title = {{Vidar}: Embodied Video Diffusion Model for Generalist Manipulation},
  year = {2025},
  eprint = {2507.12898},
  note = {arXiv:2507.12898v4},
  archivePrefix = {arXiv},
  doi = {10.48550/arXiv.2507.12898},
  url = {https://arxiv.org/abs/2507.12898v4}
}

@misc{zhong2025flowvla,
  author = {Zhong, Zhide and Yan, Haodong and Li, Junfeng and Liu, Xiangchen and Gong, Xin and Zhang, Tianran and Song, Wenxuan and Chen, Jiayi and Zheng, Xinhu and Wang, Hesheng and Li, Haoang},
  title = {{FlowVLA}: Visual Chain of Thought-based Motion Reasoning for Vision-Language-Action Models},
  year = {2025},
  eprint = {2508.18269},
  note = {arXiv:2508.18269v3},
  archivePrefix = {arXiv},
  doi = {10.48550/arXiv.2508.18269},
  url = {https://arxiv.org/abs/2508.18269v3}
}

@misc{bi2025motus,
  author = {Bi, Hongzhe and Tan, Hengkai and Xie, Shenghao and Wang, Zeyuan and Huang, Shuhe and Liu, Haitian and Zhao, Ruowen and Feng, Yao and Xiang, Chendong and Rong, Yinze and others},
  title = {{Motus}: A Unified Latent Action World Model},
  year = {2025},
  eprint = {2512.13030},
  note = {arXiv:2512.13030v2},
  archivePrefix = {arXiv},
  doi = {10.48550/arXiv.2512.13030},
  url = {https://arxiv.org/abs/2512.13030v2}
}

@misc{ma2026dit4dit,
  author = {Ma, Teli and Zheng, Jia and Wang, Zifan and Jiang, Chunli and Cui, Andy and Liang, Junwei and Yang, Shuo},
  title = {{DiT4DiT}: Jointly Modeling Video Dynamics and Actions for Generalizable Robot Control},
  year = {2026},
  eprint = {2603.10448},
  note = {arXiv:2603.10448v2},
  archivePrefix = {arXiv},
  doi = {10.48550/arXiv.2603.10448},
  url = {https://arxiv.org/abs/2603.10448v2}
}

@misc{fan2026mobilewam,
  author = {Fan, Zehua and He, Junjie and Song, Wenxuan and Wang, Xi and Lyu, Wenqi and Zhao, Linge and Li, Fuhao and You, Zihan and Yang, Yifei and Xu, Kaiming and others},
  title = {{MobileWAM}: Bridging World Action Models to Mobile Manipulation with Chain-of-Foresight},
  year = {2026},
  eprint = {2608.04657},
  note = {arXiv:2608.04657v2},
  archivePrefix = {arXiv},
  doi = {10.48550/arXiv.2608.04657},
  url = {https://arxiv.org/abs/2608.04657v2}
}

@misc{zheng2026dualwam,
  author = {Zheng, Yixin and Lyu, Jiangran and Deng, Yuntian and Liu, Kai and Zhou, Yizhou and Wang, Yizhou and Zhao, Xiaoguang and Wang, He and Zhang, Zhizheng},
  title = {{DualWAM}: Dual-System World Action Models for Asynchronous Global Planning and Local Refinement},
  year = {2026},
  eprint = {2609.24868},
  note = {arXiv:2609.24868v1},
  archivePrefix = {arXiv},
  doi = {10.48550/arXiv.2609.24868},
  url = {https://arxiv.org/abs/2609.24868v1}
}

@misc{zhang2026prowam,
  author = {Zhang, Fei and An, Zhaochong and Frost, Duncan and Wang, Yikai and Liu, Pengfei and Zhang, Ya and Drozdzal, Michal and Bar, Amir},
  title = {World Action Modeling with Progressive Visual Planning},
  year = {2026},
  eprint = {2610.02508},
  note = {arXiv:2610.02508v1},
  archivePrefix = {arXiv},
  doi = {10.48550/arXiv.2610.02508},
  url = {https://arxiv.org/abs/2610.02508v1}
}

@misc{wang2025lps,
  author = {Wang, Yiqi and Verghese, Mrinal and Schneider, Jeff},
  title = {Latent Policy Steering with Embodiment-Agnostic Pretrained World Models},
  year = {2025},
  eprint = {2507.13340},
  note = {arXiv:2507.13340v4},
  archivePrefix = {arXiv},
  doi = {10.48550/arXiv.2507.13340},
  url = {https://arxiv.org/abs/2507.13340v4}
}

@inproceedings{liu2024rdt,
  author = {Liu, Songming and Wu, Lingxuan and Li, Bangguo and Tan, Hengkai and Chen, Huayu and Wang, Zhengyi and Xu, Ke and Su, Hang and Zhu, Jun},
  title = {{RDT-1B}: A Diffusion Foundation Model for Bimanual Manipulation},
  booktitle = {International Conference on Learning Representations (ICLR)},
  year = {2025},
  eprint = {2410.07864},
  archivePrefix = {arXiv},
  doi = {10.48550/arXiv.2410.07864},
  url = {https://proceedings.iclr.cc/paper_files/paper/2025/hash/49f80e4d2471ad4f2edf4f5f1ab62339-Abstract-Conference.html}
}

@misc{cen2025worldvla,
  author = {Cen, Jun and Yu, Chaohui and Yuan, Hangjie and Jiang, Yuming and Huang, Siteng and Guo, Jiayan and Li, Xin and Song, Yibing and Luo, Hao and Wang, Fan and Zhao, Deli and Chen, Hao},
  title = {{WorldVLA}: Towards Autoregressive Action World Model},
  year = {2025},
  eprint = {2506.21539},
  note = {arXiv:2506.21539v1},
  archivePrefix = {arXiv},
  doi = {10.48550/arXiv.2506.21539},
  url = {https://arxiv.org/abs/2506.21539v1}
}

@misc{liu2026rdt2,
  author = {Liu, Songming and Li, Bangguo and Ma, Kai and Wu, Lingxuan and Tan, Hengkai and Ouyang, Xiao and Su, Hang and Zhu, Jun},
  title = {{RDT2}: Exploring the Scaling Limit of {UMI} Data Towards Zero-Shot Cross-Embodiment Generalization},
  year = {2026},
  eprint = {2602.03310},
  note = {arXiv:2602.03310v1},
  archivePrefix = {arXiv},
  doi = {10.48550/arXiv.2602.03310},
  url = {https://arxiv.org/abs/2602.03310v1}
}

@misc{yan2026svam,
  author = {Yan, Haodong and Zhong, Zhide and Zhu, Jiaguan and He, Junjie and Yuan, Weilin and Song, Wenxuan and Gong, Xin and Cai, Yingjie and Zhao, Guanyi and Yan, Xu and Liu, Bingbing and Chen, Ying-Cong and Li, Haoang},
  title = {{S-VAM}: Shortcut Video-Action Model by Self-Distilling Geometric and Semantic Foresight},
  year = {2026},
  eprint = {2603.16195},
  note = {arXiv:2603.16195v2},
  archivePrefix = {arXiv},
  doi = {10.48550/arXiv.2603.16195},
  url = {https://arxiv.org/abs/2603.16195v2}
}

@misc{lin2026worldpilot,
  author = {Lin, Zefu and Cui, Rongxu and Xu, Junjia and Jin, Xiaojuan and Li, Wenling and Fan, Lue and Zhang, Zhaoxiang},
  title = {World Pilot: Steering Vision-Language-Action Models with World-Action Priors},
  year = {2026},
  eprint = {2606.12403},
  note = {arXiv:2606.12403v1},
  archivePrefix = {arXiv},
  doi = {10.48550/arXiv.2606.12403},
  url = {https://arxiv.org/abs/2606.12403v1}
}

@misc{cui2026dreamsteer,
  author = {Cui, Hanchen and Arnaud, Sergio and Majumdar, Arjun and Dugas, Daniel and Aljalbout, Elie and Desingh, Karthik and Jatavallabhula, Krishna Murthy and Meier, Franziska},
  title = {{DREAMSTEER}: Latent World Models Can Steer {VLA} Policies During Deployment Without Any Finetuning},
  year = {2026},
  eprint = {2607.02865},
  note = {arXiv:2607.02865v1},
  archivePrefix = {arXiv},
  doi = {10.48550/arXiv.2607.02865},
  url = {https://arxiv.org/abs/2607.02865v1}
}

@misc{wang2026worlddit,
  author = {Wang, Sen and Praveen, R. Gnana and Roy, Bidhan and Villagra, Marcos},
  title = {{WorldDiT}: A Unified Diffusion Architecture for World and Action Modeling},
  year = {2026},
  eprint = {2607.23909},
  note = {arXiv:2607.23909v2},
  archivePrefix = {arXiv},
  doi = {10.48550/arXiv.2607.23909},
  url = {https://arxiv.org/abs/2607.23909v2}
}

@misc{jiang2026arwam,
  author = {Jiang, Yicheng and Gan, Zesen and Wang, Xiaobo and He, Tianlun and Zhao, Chenxu and Wu, Minghui and Wang, Xinyue and Wang, Jiaxu and He, Junhao and Wang, Jianan and Shao, Qiming},
  title = {{AR-WAM}: A Visual-Conditioned Agent-Ready World Action Model for Robotic Manipulation},
  year = {2026},
  eprint = {2609.23578},
  note = {arXiv:2609.23578v2},
  archivePrefix = {arXiv},
  doi = {10.48550/arXiv.2609.23578},
  url = {https://arxiv.org/abs/2609.23578v2}
}

@misc{owolabi2026smolwam,
  author = {Owolabi, Timi and Olawore, Hikmah and Adelakun, Frances and Oyewumi, Ayotomiwa},
  title = {{SmolWAM}: A Latent World-Action Model for Robotic Manipulation on Edge Devices},
  year = {2026},
  eprint = {2610.13740},
  note = {arXiv:2610.13740v1; NeurIPS 2026 Robot Learning with World Models Workshop},
  archivePrefix = {arXiv},
  doi = {10.48550/arXiv.2610.13740},
  url = {https://arxiv.org/abs/2610.13740v1}
}

@misc{xu2026uniwam,
  author = {Xu, Jingbo and Fang, Jianjie and Li, Zhuohang and Song, Zihao and Wang, Zhaolu and Liu, Xvyuan and Zhang, Xin and Su, Haisheng and Tang, Yinzhou and Gao, Chen and Wu, Wei and Li, Yong},
  title = {{UniW(A)M}: A Unified Mixture-of-Experts Framework for World and World-Action Models},
  year = {2026},
  eprint = {2610.18697},
  note = {arXiv:2610.18697v2},
  archivePrefix = {arXiv},
  doi = {10.48550/arXiv.2610.18697},
  url = {https://arxiv.org/abs/2610.18697v2}
}

@inproceedings{loshchilov2019adamw,
  author = {Ilya Loshchilov and Frank Hutter},
  title = {Decoupled Weight Decay Regularization},
  booktitle = {International Conference on Learning Representations (ICLR)},
  year = {2019},
  eprint = {1711.05101},
  archivePrefix = {arXiv},
  doi = {10.48550/arXiv.1711.05101},
  url = {https://arxiv.org/abs/1711.05101}
}

@misc{huang2026medvlsynther,
  author = {Xiaoke Huang and Ningsen Wang and Hui Liu and Xianfeng Tang and Yuyin Zhou},
  title = {MedVLSynther: Synthesizing High-Quality Visual Question Answering from Medical Documents with Generator-Verifier LMMs},
  year = {2026},
  eprint = {2510.25867},
  note = {arXiv:2510.25867v1},
  archivePrefix = {arXiv},
  doi = {10.48550/arXiv.2510.25867},
  url = {https://arxiv.org/abs/2510.25867v1}
}

@misc{openai2026gpt61sol,
  author = {{OpenAI}},
  title = {GPT-6.1 Sol Model},
  year = {2026},
  url = {https://developers.openai.com/api/docs/models/gpt-6.1-sol}
}

@misc{openai2026gpt6astra,
  author = {{OpenAI}},
  title = {GPT-6 Astra Model},
  year = {2026},
  url = {https://developers.openai.com/api/docs/models/gpt-6-astra}
}

@misc{anthropic2026claudeopus55,
  author = {{Anthropic}},
  title = {Introducing Claude Opus 5.5},
  year = {2026},
  url = {https://www.anthropic.com/claude-opus-5-5}
}

@misc{wang2026glancewam,
  author = {Linhan Wang and Zijian An and Mingyuan Zhang and Chen Dai
            and Yi Xu and Can Cui and Jiayan Wang and Zichong Yang
            and Yinlin Chen and Lifeng Zhou and Chang-Tien Lu},
  title = {{GlanceWAM}: Sparse Test-Time Imagination for World-Action Models},
  year = {2026},
  eprint = {2608.23927},
  archivePrefix = {arXiv},
  doi = {10.48550/arXiv.2608.23927},
  url = {https://arxiv.org/abs/2608.23927}
}

@article{zhou2026steeract,
  title={SteerAct: Unlocking Action Models through Few-Shot Temporal Steering},
  author={Zhou, Kaichen and Li, Zhiyan and Gao, Chongkai and Wang, Yuhan and Huang, Wenlong and Wang, Maggie and Zhan, Fangneng and Li, Manling and Wang, Qianqian and Schwager, Mac and others},
  journal={arXiv preprint arXiv:2610.25632},
  year={2026}
}

@article{zhou2026t,
  title={T-WLA: Bridging Slow Vision and Fast Touch},
  author={Zhou, Kaichen and Chen, Yuzhen and Yao, Hannah and Jiang, Chonghe and Fu, Rao and Yu, Xihang and Dai, Wei and Kabbarah, Bashar and Chen, Haoyu and Goluguri, Ishita and others},
  journal={arXiv preprint arXiv:2610.28814},
  year={2026}
}
